\documentclass[10pt,twocolumn,letterpaper]{article}

\usepackage[pagenumbers]{cvpr} 

\renewcommand{\baselinestretch}{0.97}   
\usepackage[subtle]{savetrees} 

\def\sepappendix{0}

\usepackage{xspace}
\newcommand{\method}{Manicraft\xspace}        
\newcommand{\dataset}{\method-20K\xspace}   
\newcommand{\bench}{\method-Bench\xspace}   

\usepackage[table]{xcolor}   
\usepackage{pifont}
\newcommand{\cmark}{\ding{51}}
\newcommand{\xmark}{\ding{55}}
\definecolor{tabband}{gray}{0.90}
\definecolor{tabzebra}{gray}{0.965}
\newcommand{\tabzebra}[1][2]{\rowcolors{#1}{}{tabzebra}}                     
\newcommand{\tabgroup}[2]{\rowcolor{tabband}\multicolumn{#1}{@{}l}{#2}\\}   
\newcommand{\tpl}[1]{\textsf{#1}}                                           
\newcolumntype{P}[1]{>{\raggedright\arraybackslash}p{#1}}                    
\newcommand{\mm}[2]{\makebox[1.8em][r]{#1}\,/\,\makebox[1.8em][l]{#2}}      

\usepackage{textcomp}
\usepackage{listings}
\usepackage[most]{tcolorbox}
\makeatletter\@ifundefined{OT1\string\textquotedbl}{\DeclareTextSymbol{\textquotedbl}{OT1}{34}}{}\makeatother

\newcommand{\appendixref}[2]{%
    \if\sepappendix1%
    #1
    \else%
    #2
    \fi%
}

\def\confName{CVPR}
\def\confYear{2027}

\definecolor{cvprblue}{rgb}{0.21,0.49,0.74}
\usepackage[pagebackref,breaklinks,colorlinks,allcolors=cvprblue]{hyperref}

\title{\method: Agentic Manipulation of Articulated Objects}

\author{
  Fernando Julio Cendra\textsuperscript{1}
  \hspace{1.5em}
  Shangzhe Wu\textsuperscript{2\textdagger}
  \hspace{1.5em}
  Gül Varol\textsuperscript{1\textdagger}
  \\[0.5em]
  \normalsize{
    \textsuperscript{1}LIGM, École des Ponts, IP Paris, UGE, CNRS
    \qquad
    \textsuperscript{2}University of Cambridge
  }
  \\[0.4em]
  {\normalsize\url{https://manicraft-agent.github.io}}
}

\begin{document}
\setlength{\floatsep}{0.50\floatsep}
\setlength{\textfloatsep}{0.50\textfloatsep}
\setlength{\dblfloatsep}{0.50\dblfloatsep}
\setlength{\dbltextfloatsep}{0.50\dbltextfloatsep}
\setlength{\abovedisplayskip}{3pt}
\setlength{\belowdisplayskip}{3pt}

\twocolumn[{%
\renewcommand\twocolumn[1][]{#1}%
\maketitle
\vspace{-3.4em}
\begin{center}
    \includegraphics[width=\textwidth]{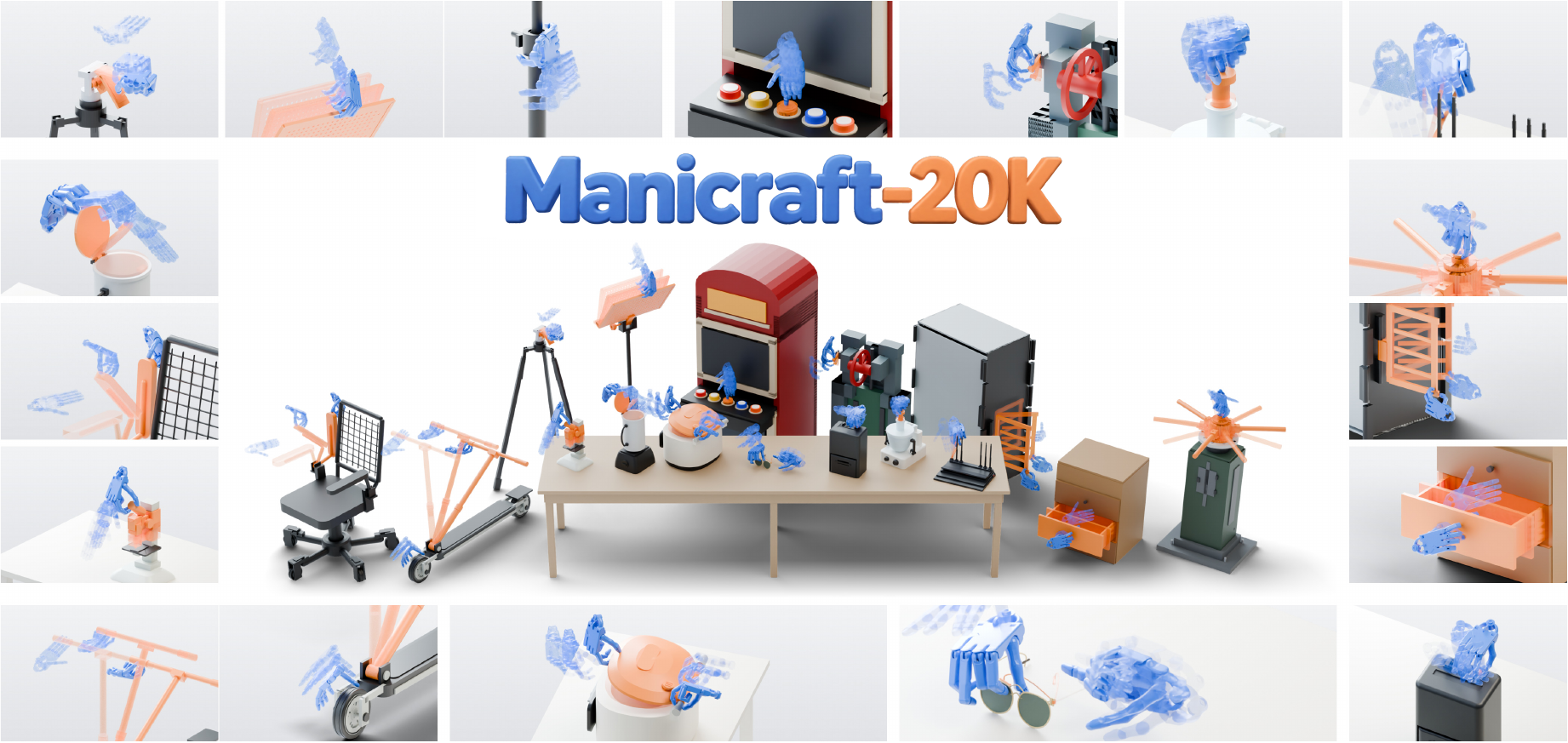}
    \captionsetup{hypcap=false}
    \captionof{figure}{
    We present \method, an agentic framework that synthesizes dexterous manipulation episodes for articulated objects. Using \method, we construct \dataset, a dataset of 23,316 simulation-ready episodes covering diverse hand-object interactions. Each episode is simulated separately. Hands are blue and the moving part is orange; earlier poses are drawn translucent (lighter: reaching, darker: mid-motion).
    }
    \label{fig:teaser}
\end{center}
}]

\def\thefootnote{\textdagger}
\footnotetext{Equal advising.}
\def\thefootnote{\arabic{footnote}}

\begin{abstract}
Learning to manipulate articulated objects requires diverse data that couple hand motion, contact, and part articulation.
Capturing such data requires physical objects, human demonstrations, and 3D annotation or reconstruction, and the captured motion must be retargeted and tracked before it can be executed in physics simulation.
Agentic coding is emerging as an approach to synthetic data generation, with recent methods constructing articulated 3D assets as executable programs that an agent iteratively runs and revises.
We present \method, an agentic framework that extends this approach from asset construction to hand-object interaction, synthesizing manipulation episodes from simulation-ready articulated assets and task instructions.
A large language model (LLM) agent selects contact candidates derived from asset geometry, adapts reusable hand templates, assigns hand roles, and writes executable motion programs.
It tests these programs in physics simulation and revises them using feedback on contact, articulation progress, and object base motion, without per-object demonstrations or manually annotated affordance keypoints.
Using \method, we construct \dataset, a dataset of 23,316 simulation-ready manipulation episodes over 7,914 object instances from 240 categories.
Experiments show that \method outperforms baseline methods on articulated manipulation tasks, and that pretraining on \dataset data improves performance on hand-object motion generation tasks.
\end{abstract}
\section{Introduction}
\label{sec:intro}

Dexterous robots must be able to manipulate articulated objects, for example to open a lid, turn a knob, or pull out a drawer.
Learning this skill requires interaction data that covers a wide range of objects and articulation mechanisms.
Ideally, such data should also be simulation-ready, \ie, executable in a physics simulator, so that it can be used directly to train robot policies~\cite{rajeswaran2018learning,jiang2025dexmimicgen}.

Such data is difficult to obtain.
Capturing human demonstrations does not scale well: each new object must be scanned and its parts modeled, and tracking the hands and moving parts under heavy occlusion requires dense capture rigs~\cite{fan2023arctic,kim2025parahome} or manual annotation~\cite{liu2022hoi4d}.
Reconstruction from monocular or egocentric video~\cite{fan2024hold,wu2026hug} avoids such rigs, but mostly recovers rigid objects or static grasps rather than moving parts.
As a result, captured datasets contain few articulated objects, \eg, 11 in ARCTIC~\cite{fan2023arctic}, a standard benchmark to study articulated object interaction.
Moreover, captured data records human hand motion without forces, so it must be retargeted to a robot hand and tracked with a physics-based controller before it can be executed in simulation, which is itself an active research problem~\cite{liu2025dextrack,li2025maniptrans,mandi2025dexmachina}.
Synthetic pipelines avoid laborious manual capture, but existing ones are limited to static grasps~\cite{wang2023dexgraspnet,zhang2024dexgraspnet2,chen2025dexonomy}, cover few articulated categories~\cite{wang2025synhlma,ye2025dex1b}, or require human demonstrations for each task~\cite{jiang2025dexmimicgen,zhu2024contactart}. 

Agentic coding has recently emerged as a scalable way to generate 3D data.
Large language model (LLM) agents write, execute, and revise code through a harness, the system around the LLM that provides their tools and feedback. 
Such agents have been used to generate simulation-ready articulated object assets~\cite{le2025articulateanything,shui2026articad,lin2026procedura,cai2026artisan,zhou2026articraft}, and Articraft~\cite{zhou2026articraft} used this approach to build a dataset of over 10K such assets.
In this paper, we bring this approach to dexterous hand-object interaction.
We introduce \method, an agentic system that synthesizes dexterous manipulation of articulated objects: given a simulation-ready asset and a task instruction, an LLM agent writes the manipulation as a motion program, executes it in physics simulation, and revises it based on the outcome. Resulting motions are illustrated in Fig.~\ref{fig:teaser}.

The main difficulty is that dexterous manipulation requires precise contact.
An LLM can decide which part to act on, whether to grasp or push it, and whether the other hand should hold the object, but it cannot reliably specify where each finger should go: when it writes the interaction directly as keypoint trajectories, the LLM used by our agent solves only 5\% of our benchmark tasks (Sec.~\ref{sec:benchmark_results}).
We therefore build three tools into the harness through which the agent acts (\cref{fig:framework}).
First, contact candidates computed from part geometry, together with a library of hand templates based on a grasp taxonomy~\cite{feix2016grasp}, let the agent choose where and how to make contact, and a solver fits the hand to the object accordingly.
Second, the agent describes the hand motion as a short parameterized program, which a compiler turns into control targets.
Third, the simulator reports task progress, contact, and object motion, from which the agent identifies failures, such as a slipping grasp or a hand that moves the whole object instead of the part, and revises its choices.

Because \method needs only a simulation-ready asset and a task instruction, it scales with the asset library.
We apply it to Articraft-10K~\cite{zhou2026articraft}, where an asset can have several articulated parts, each with an LLM-generated task instruction. Keeping only the successful episodes yields \dataset, a dataset of 23,316 simulation-ready manipulation episodes over 7,914 objects from 240 categories, which can be used directly as demonstrations for robot learning.
On \bench, a benchmark of 100 articulated manipulation tasks evaluated in simulation, \method succeeds on 83\% of the tasks, compared with 22\% for the strongest baseline, and ablations show that each component contributes.
Finally, we pretrain BimArt~\cite{zhang2025bimart} for object-conditioned and Text2HOI~\cite{cha2024text2hoi} for text-conditioned hand-object motion generation on \dataset before finetuning on ARCTIC~\cite{fan2023arctic}.
This pretraining reduces hand-object penetration in both models and improves text fidelity for Text2HOI.

To summarize, we make the following contributions:
(1)~\method, an agentic system that synthesizes dexterous manipulation of articulated objects in physics simulation, without per-object demonstrations or annotated affordances;
(2)~a harness that allows an off-the-shelf LLM to produce precise contact, combining geometry-derived contact candidates and hand templates with parameterized motion programs and simulation feedback; and
(3)~\dataset, a dataset of 23,316 simulation-ready manipulation episodes, together with \bench, a benchmark for evaluating manipulation synthesis.

\section{Related Work}
\label{sec:related_work}

\noindent\textbf{Real-world hand-object capture.}
Hand-object datasets record real hand and object motion with motion capture and multi-view RGB-D rigs~\cite{taheri2020grab,hampali2020honnotate,chao2021dexycb}, and later datasets scale subjects, objects, and bimanual tasks, including egocentric multi-view capture~\cite{zhan2024oakink2,fu2025gigahands,banerjee2025hot3d,rim2026show3d}.
A few datasets, some capturing the full body, track articulated parts such as laptop lids, drawers, and cabinet doors~\cite{liu2022hoi4d,fan2023arctic,kim2025parahome,jiang2023chairs,lu2025humoto,gong26lthoi}.
Portable capture systems~\cite{wang2024dexcap,xu2025dexumi,xie2026dexport}, egocentric grasp propagation~\cite{wu2026hug}, and monocular reconstruction~\cite{hasson21homan,fan2024hold,wang2026arthoi} reduce acquisition cost.
However, coverage remains tied to physically available objects, since each new object requires scanning, and part tracking: most datasets track rigid objects (\eg, 33 in HOT3D~\cite{banerjee2025hot3d}), and captured articulated object sets are small (\eg, 11 in ARCTIC~\cite{fan2023arctic}) compared with simulation-ready asset libraries~\cite{xiang2020sapien,zhou2026articraft}.
\method generates episodes directly from such assets, so coverage scales with the asset library rather than the capture setup.

\noindent\textbf{Hand-object interaction synthesis.}
Early methods synthesize grasps and manipulation through motion planning~\cite{koga1994planning}, data-driven retrieval~\cite{li2007data}, and physics-based synthesis and trajectory optimization~\cite{ye2012synthesis,mordatch2012contact}.
Learning-based methods built on MANO~\cite{romero2017embodied} predict static grasps~\cite{karunratanakul2020grasping,jiang2021hand,ye2023affordance} and generate hand-object motion conditioned on object trajectories~\cite{zhang2021manipnet,zhou2022toch}, text~\cite{cha2024text2hoi,christen2024diffh2o,huang2025hoigpt,zhang2026handx}, or high-level instructions~\cite{xu2024interdreamer,zhang2025openhoi,wu2025hoifhli}, but they mostly focus on rigid objects.
For articulated objects, recent models synthesize bimanual and text-conditioned interactions~\cite{zheng2023cams,zhang2025manidext,zhang2025bimart,pi2025coda,wang2025synhlma,song2026jointhoi}, while reinforcement learning (RL) policies enforce physical plausibility~\cite{christen2022dgrasp,zhang2024artigrasp}.
These models are trained on captured datasets such as GRAB~\cite{taheri2020grab}, ARCTIC~\cite{fan2023arctic}, and HOI4D~\cite{liu2022hoi4d}, inheriting their small object coverage, and kinematic outputs may violate contact and articulation constraints under physics. 
In contrast, \method generates training data for such models: physically simulated episodes over thousands of objects, in which the part moves through contact rather than along a given trajectory.

\noindent\textbf{Synthetic dexterous manipulation data.}
Synthetic datasets render planned grasps~\cite{hasson2019obman}, manually pose hands with part-level affordance labels~\cite{jian2023affordpose}, or synthesize grasps at scale by optimizing grasp-quality objectives, such as differentiable force closure, and validate them in simulation~\cite{turpin2022graspd,wang2023dexgraspnet,zhang2024dexgraspnet2,chen2025bodex,chen2025dexonomy,zurbrugg2025graspqp,zhang2024graspxl}.
Beyond grasps, demonstrations are generated from a few teleoperated ones~\cite{mandlekar2023mimicgen,jiang2025dexmimicgen} or retargeted from human motion and tracked with physics-based controllers~\cite{liu2025dextrack,li2025maniptrans,mandi2025dexmachina,berndt2026pihand}, and hybrid datasets augment motion capture with physics-based rollouts~\cite{xu2025dexcanvas}.
For articulated objects, prior work provides RL benchmarks~\cite{rajeswaran2018learning,bao2023dexart,geng2023partmanip}, simulated teleoperation~\cite{zhu2024contactart}, RL-generated sequences on seven PartNet-Mobility categories~\cite{wang2025synhlma}, and optimized single-hand articulation~\cite{ye2025dex1b} (Tab.~\ref{tab:interaction_data}).
These datasets are limited to static grasps, require per-object human references, or cover few articulated categories.
\method instead constructs large-scale simulation-ready manipulation episodes without per-object human references, placing each object in a scene and revising contacts and hand roles from feedback on contact, articulation, and base motion.
\begin{table} 
\centering
\begingroup
\footnotesize
\setlength{\tabcolsep}{1pt}
\renewcommand{\arraystretch}{1.12}
\begin{tabular*}{\columnwidth}{@{\extracolsep{\fill}}lccccccc@{}}
\toprule
Dataset & Cats. & Inst. & Eps. & Bi. & Sim. & Scene & Acquisition \\
\midrule
ARCTIC~\cite{fan2023arctic} & 11 & 11 & 339 & $\checkmark$ & $\times$ & $\times$ & MoCap \\
HOI4D~\cite{liu2022hoi4d} & 9 & 360$^{\ddagger}$ & 1,611$^{\ddagger}$ & $\times$ & $\times$ & $\checkmark$ & RGB-D \\
ParaHome~\cite{kim2025parahome} & 8 & 8$^{\S}$ & 207$^{\S}$ & $\checkmark$ & $\times$ & $\checkmark$ & MoCap \\
Dex1B~\cite{ye2025dex1b} & - & $64^{*}$ & - & $\times$ & $\checkmark$ & $\checkmark$ & Synth. \\
SynHLMA~\cite{wang2025synhlma} & 7 & 256 & 51,200 & $\times$ & $\checkmark$ & $\times$ & RL \\
HumanoidGen~\cite{jing2025humanoidgen} & 3 & 3$^{\dagger}$ & 1,000$^{\dagger}$ & $\checkmark$ & $\checkmark$ & $\checkmark$ & Agentic \\
\midrule
\shortstack[l]{\textbf{Ours}} & 240 & 7,914 & 23,316 & $\checkmark$ & $\checkmark$ & $\checkmark$ & Agentic \\
\bottomrule
\end{tabular*}
\caption{\textbf{Comparison of articulated-object manipulation data.}
Cats./Inst.: dataset-specific categories and unique instances or 3D models.
Eps.: source-defined episodes (recordings or rollouts), possibly with multiple actions.
Bi.: supports two-hand manipulation (ours uses one or two hands per task).
Sim.: executed in physics simulation.
Scene: scene geometry (\eg, table, room).
$^{\ddagger}$Recordings with articulated targets, not all of which move a joint.
$^{\S}$8 articulated of 22 objects; not all captures are articulated.
$^{*}$43 training and 21 test objects.
$^{\dagger}$Released articulated training subset; duplicate exports excluded.
MoCap: motion capture; Synth.: learned synthesis; RL: reinforcement learning; Agentic: agent-guided generation.}
\label{tab:interaction_data}
\endgroup
\end{table}

\noindent\textbf{Articulated object assets.}
Articulated asset datasets annotate CAD models~\cite{mo2019partnet,xiang2020sapien,geng2023gapartnet}, scan real objects~\cite{liu2022akb48,artykov2026articulation}, add physical attributes~\cite{cao2025physx,iliash2026artiverse}, or use procedural generation~\cite{joshi2025infinigensim}, while large mesh repositories~\cite{deitke2023objaverse} lack articulation.
Learning-based methods reconstruct articulated assets~\cite{jiang2022ditto,liu2023paris,chen2024urdformer,li2026particulate,li2026instruct-particulate} or generate part layouts and joints~\cite{liu2024cage,liu2025singapo,cao2026physxanything}, and language models express articulation as code~\cite{mandi2025real2code,qiu2025articulateanymesh}.
Building on program-based 3D agents~\cite{hu2024scenecraft,lu2025ll3m}, agentic methods write and validate articulated assets through actor-critic refinement~\cite{le2025articulateanything,gao2026lam}, attachment constraints~\cite{shui2026articad,lin2026procedura}, domain-specific interfaces~\cite{zhou2026articraft}, and physics feedback~\cite{cai2026artisan}, or recover them from video~\cite{mazur2026agentstar}.
These methods produce simulation-ready articulated assets, but an asset specifies geometry and kinematics rather than how hands should contact and actuate it. 
\method builds on Articraft's assets~\cite{zhou2026articraft} and extends agentic generation from assets to hand-object interaction.

\noindent\textbf{Agentic interaction generation.}
LLM agents refine their outputs through tool use, execution feedback, and self-reflection~\cite{yao2023react,madaan2023selfrefine,wang2024voyager}.
In robotics, LLMs write policy code, compose spatial constraints, and design rewards~\cite{ahn2022saycan,liang2023code,huang2023voxposer,huang2024rekep,ma2024eureka}, and generative simulation pipelines and coding agents produce tasks and demonstrations at scale, including drawers and doors~\cite{ha2023scaling,wang2024gensim,hua2025gensim2,wang2024robogen,mu2025robotwin,kang2026coenv,fu2026capx}, but mostly for parallel-jaw grippers.
In vision and graphics, LLMs plan human-object interactions or tokenize hand motion for generation~\cite{zhan2024oakink2,xu2024interdreamer,huang2025hoigpt,zhang2025openhoi,wu2025hoifhli}, but output kinematic motion without simulation-based verification.
For dexterous hands, prior methods chain constraints over manually annotated keypoints~\cite{jing2025humanoidgen}, track coarse trajectories drafted by vision-language models with residual RL~\cite{debakker2025scaffolding}, generate tasks solved by RL~\cite{chen2025gendexhand}, or solve long-horizon tasks with coding agents~\cite{shen2026embodiedswe}, and thus rely on annotated affordances, per-task policy learning, or instance-specific solutions.
\method derives contacts from asset geometry and hand templates, writes executable motion programs, and revises them from simulation feedback, without per-object demonstrations or annotated affordance keypoints.

\section{\method}
\label{sec:method}

\begin{figure*}[t]
    \centering
    \includegraphics[width=\textwidth]{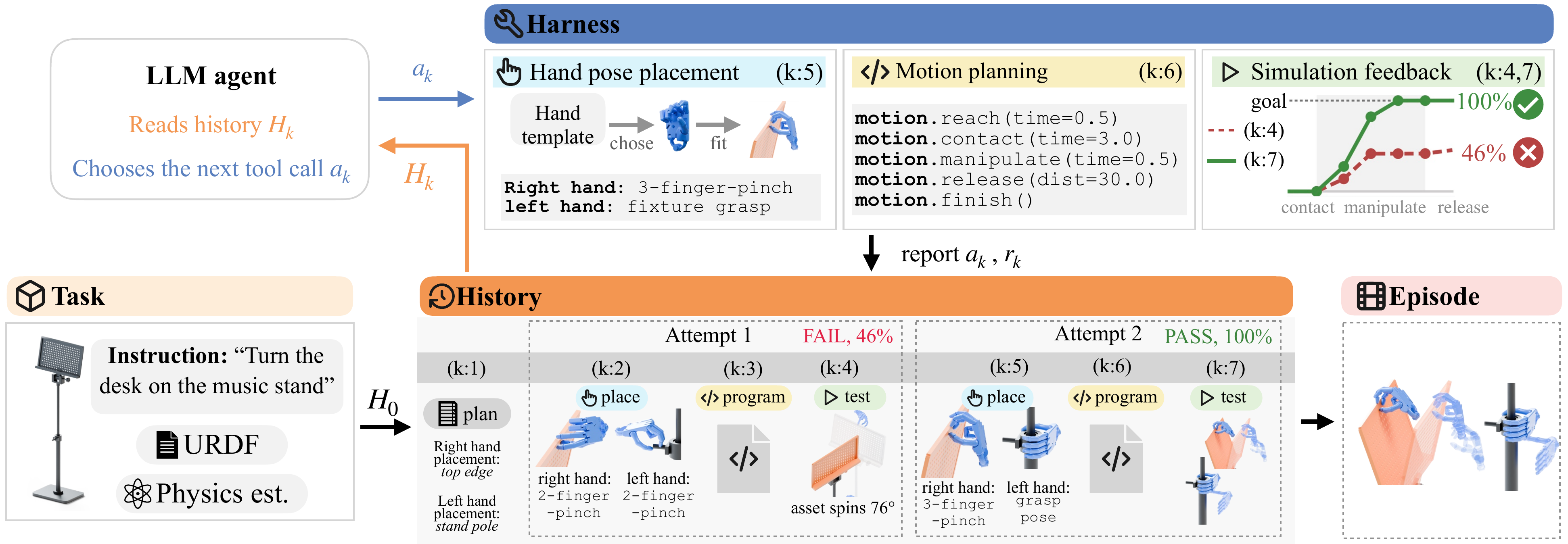}
\caption{\textbf{Overview of \method.} Given an articulated object and an instruction, the harness initializes the interaction history $H_0$ with the task, the object, and its contact candidates.
At each turn $k$, the LLM agent reads $H_k$ and issues one tool call $a_k$: construct a hand pose candidate, program its motion, or test it in simulation.
The harness runs the call and appends its report $r_k$ to the history.
Bottom: for ``Turn the desk on the music stand'', hand pose fails because it spins the stand (progress 46\%).
The agent selects a new hand pose, whose motion program reaches the goal (progress 100\%).}
    \label{fig:framework}
\end{figure*}

\method synthesizes manipulation episodes from simulation-ready articulated assets and task instructions.
In each episode, one or two simulated hands move a target part of the object to a goal configuration (Fig.~\ref{fig:framework}).
\method divides the work between an LLM agent and the harness around it.
The agent makes the high-level decisions of the interaction, \ie, where to contact the part, which hand shape to use, and whether the other hand should hold the object. It also writes the motion as a program.
The harness provides three tools that turn these decisions into precise hand poses and executable motions and test them in physics simulation.
Starting from an interaction plan, the agent tries hand poses and programs in simulation and revises its choices until a program reaches the goal.
We describe the tasks and assets in Sec.~\ref{sec:preprocessing} and the harness in Sec.~\ref{sec:agentic_framework}, and then present the resulting dataset, \dataset, in Sec.~\ref{sec:dataset}.

\subsection{Tasks and Object Assets}
\label{sec:preprocessing}

\noindent\textbf{Assets.}
We use the articulated 3D assets in Articraft-10K~\cite{zhou2026articraft}, which contain 3D geometries, part hierarchies, part names and types, and joint parameters.
To prepare them for physics simulation, we annotate each one with a single LLM query, given its asset's description, its URDF~\footnote{Unified Robot Description Format (URDF), a commonly used XML format for representing articulated 3D assets.}, and two rendered views.
The LLM predicts the object's name, orientation, support type (\eg, freestanding on a desk or the floor, or mounted on a wall or ceiling), materials, and plausible mass range, and which moving parts should be manipulated.
We estimate each link's mass and inertia from its geometry and material density, scaling the non-moving links toward the predicted mass range, and set joint friction and damping from these masses by rule, so the simulator uses inferred rather than measured properties.
We place each asset in the scene of its support type, with a free base if freestanding and a fixed base if mounted. 
From the derived properties, we also precompute the force or torque required to move each part and, for a freestanding object, whether its base must be held while the part moves (more details in \appendixref{Appendix~A.1}{Appendix~\ref{supp:annotation}}).

\noindent\textbf{Tasks.}
From these LLM annotations, we generate tasks, one for each selected part, or one per direction if the part can move both ways (\eg, turning a lever clockwise or counterclockwise), so an asset can have several tasks.
A task specifies a target joint of the object with initial and goal values $q_0$ and $q^\star$, an instruction that states it in natural language using the LLM's object and part names, \eg, ``Turn the leftmost toggle lever on the fidget toy fully counterclockwise''.
Both are given to the agent: the instruction describes the task, and the joint values make it measurable through the task's progress,
\begin{equation}
    p(t) = \frac{q(t)-q_0}{q^\star-q_0},
    \label{eq:task_progress}
\end{equation}
where $q(t)$ is the joint value at time $t$.
The \emph{success rule} requires the progress to end within 10\% of the goal.
The \emph{ending condition} determines when the rule is checked: after the hand withdraws (\emph{release}, \eg, a drawer that stays open), or during the hold (\emph{sustained hold}, \eg, a lid that falls back).

\subsection{The Harness: Three Tools for Hand Pose,\\ Motion, and Feedback}
\label{sec:agentic_framework}
Through the harness, the agent controls two floating Shadow hands~\cite{shadowrobot_hand}: a \emph{manipulating} hand actuates the target part, and an optional \emph{supporting} hand grasps the object's body to stabilize it.
The agent acts in turns.
At turn $k$, it reads the interaction history $H_k$ and issues a tool call $a_k$, which the harness validates and executes, adding a structured report $r_k$ to form $H_{k+1}$.
The initial history $H_0$ holds the instruction and success rule, each step's target joint with its estimated mechanics (\eg, mass, required force, and whether the base must be held), rendered views, the contact candidates and hand templates, and the budgets, \ie, the maximum number of turns the agent may use.
Every report ends with a summary of the hand poses and programs tried and outcomes, and the remaining budgets.
Before placing a hand pose, the agent writes an interaction plan, which states how a person would perform the task and the role of each hand, and revises it as evidence accumulates.
Each attempt produces a program, \ie, a hand pose and its motion, which the agent tests in simulation. The harness provides one tool for each step:
\emph{hand pose placement} fits a hand template to a contact candidate on the part (Sec.~\ref{sec:hand_pose}), 
\emph{motion programs} turn the agent's program into hand motion (Sec.~\ref{sec:motion}), 
and \emph{simulation feedback} runs the motion and reports its outcome (Sec.~\ref{sec:feedback}).
Each tool returns its result in the report $r_k$.

\subsubsection{Hand pose placement
}
\label{sec:hand_pose}

Instead of having the LLM specify hand joint coordinates directly, which it does unreliably (Sec.~\ref{sec:benchmark_results}), we let the agent choose \emph{contact candidates}, which specify where and from which direction to contact the part, and a \emph{hand template}. The harness then fits the template to the candidate.

\noindent \textbf{Contact candidates.} Contact candidates are computed from the target part's collision geometry, and each has one of five contact types: pinch, edge grip, twist, hook, or push.
The three rendered views in $H_0$ show the object and two close-ups of the part, with each candidate drawn as a labeled dot and a short line toward its approach side.
A harness-generated description gives each candidate's geometry, approach side, and required force, derived from the part's precomputed force or torque (Sec.~\ref{sec:preprocessing}), \eg, ``a 22\,mm edge strip reached from the left, requiring a force of about 4\,N''.

\begin{figure}
    \centering
    \includegraphics[width=0.85\columnwidth]{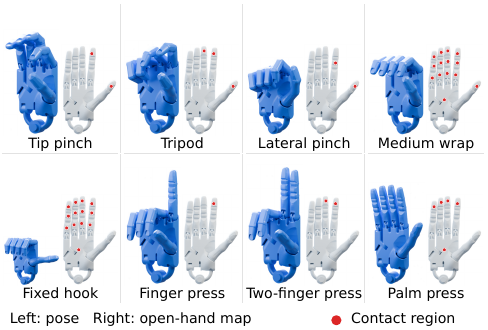}
    \caption{\textbf{Representative hand templates and their intended contact regions.}
    Each pair shows a template's canonical configuration (left) and an open reference hand (right).
    Red points mark the regions intended to contact the object; they are defined per template, not measured during an interaction.
    The solver fits the chosen template to each part’s surface.}
    \label{fig:hand_templates}
\end{figure}

\noindent \textbf{Hand templates.} Each hand template pairs a canonical finger configuration with intended contact regions on the hand (Fig.~\ref{fig:hand_templates}) and a short text on when to use it, \eg, a tripod grasp for knobs and dials.
Unlike contact candidates, which are computed for each part, templates are shared across all objects.
The library contains the 33 grasp types of the GRASP taxonomy~\cite{feix2016grasp}, posed for the Shadow hands by Dexonomy~\cite{chen2025dexonomy}, and five pressing postures that we add because many parts, such as buttons and pedals, are pressed rather than grasped.
For each contact candidate, the harness suggests templates that suit its contact type and size, \eg, a fingertip push for a small push candidate and a palm press for a large one, but the agent may choose any template.

\noindent\textbf{Fitting.}
The chosen hand template may not fit the target part precisely, so we fit it to the part in two stages.
First, the agent's LLM, in a separate call outside the interaction history, places each intended contact region of the template at a target point on the part's surface near the chosen candidate and sets the hand's orientation for the chosen hand (left or right).
A solver then computes, in closed form, the wrist pose that best aligns these regions with their target points, and closes each finger onto the surface by adjusting its curl within a fraction of its joint range, so the pose keeps the template's hand shape.
It accepts the pose if the contact regions lie on the surface without excessive penetration, the thumb opposes the fingers in a grasp, and the hand can approach and retreat without collision.
A fitted pose may still fail to move the part, so the harness then screens each pose of the manipulating hand with a short \emph{joint-axis motion}, which moves the hand rigidly with the part or, for a push posture, presses along the part's motion (grasp-following or pressing in Sec.~\ref{sec:motion}).
Each run is repeated in further hand orientations and with the base both free and fixed, so a pose that moves the part only with a fixed base is flagged as needing the supporting hand.
If no orientation moves the part, the harness screens the other suggested templates at the same contact candidate, with either hand.
Poses that the solver accepts or whose screening run reaches sufficient progress are reported to the agent, with these runs as ready-to-use motion programs.
Without the agent and simulation feedback, template search solves only 17\% of the benchmark tasks (Sec.~\ref{sec:ablations}), so the agent still decides which pose to use and how to program its motion.

\subsubsection{Motion programs}
\label{sec:motion}

For a placed hand pose, the agent writes a motion program, a structured specification of the hand motion in four phases: reaching, contact, manipulation, and release.
The harness plans collision-free paths to and from the part, and the program sets what happens along them.
In \emph{reaching}, the hand approaches the placed pose with open fingers.
In \emph{contact}, the fingers close to the fitted configuration, and a hand that stopped short moves onto the part.
\emph{Manipulation} uses one of three modes.
\emph{Grasp-following} moves the hand rigidly with the part:
\begin{equation}
    \hat{T}_{\mathrm{w}}(t)
    = \hat{T}_{\mathrm{part}}(t)\,
      \hat{T}_{\mathrm{part}}(0)^{-1}\,T_{\mathrm{w}}(0),
    \label{eq:part_following}
\end{equation}
where hats mark planned poses of the wrist ($T_{\mathrm{w}}$) and the part ($T_{\mathrm{part}}$), $\hat{T}_{\mathrm{part}}(t)$ follows the planned joint value from $q_0$ toward $q^\star$, and $t=0$ is the start of manipulation.
\emph{Pressing}, used with push postures, targets the contact regions slightly beyond the moving surface, so the hand keeps pushing.
\emph{Keyframes} set target progress values with separate wrist and finger behaviors, so the fingers rather than the wrist can move the part.
The program also sets the duration and travel, an optional stop at a given progress, and a final dwell.
In \emph{release}, the hand keeps holding the part for a sustained-hold ending, and otherwise opens while backing away or after sliding off along the joint axis, and then returns to its initial pose.
The harness compiles the program into wrist and finger targets, tracked by proportional-derivative (PD) controllers, and rejects programs that collide with the scene.

\begin{figure*}
    \centering
    \includegraphics[width=\textwidth]{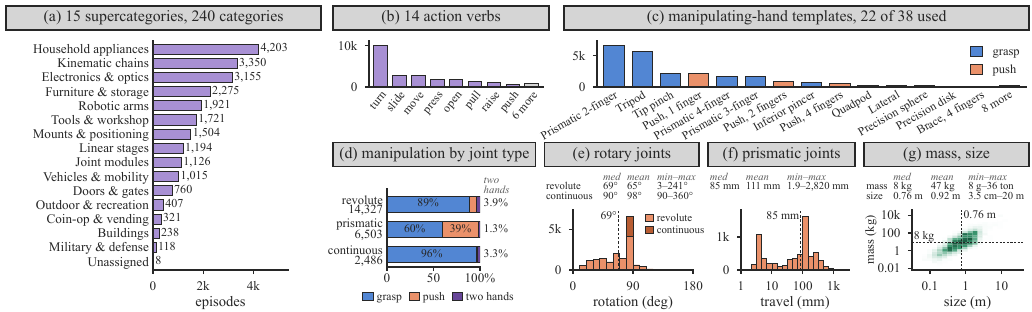}
\caption{\textbf{Statistics of \dataset.} 23,316 manipulation episodes on 7,914 objects in 240 categories, each meeting its task's goal in physics simulation. (a)~Episodes per supercategory. (b)~Instruction verbs. (c)~Manipulating-hand templates; push postures (orange) move the part without grasping it. (d)~Manipulation by joint type; with two hands, a supporting hand holds the object (734 episodes, 3.1\%). (e)~Rotation per task, continuous joints stacked (quarter turns; 78 full turns off the axis). (f)~Prismatic travel (log scale). (g)~Mass (1~ton~=~1,000\,kg) against largest dimension (log scales). (e-g) list the median (med), mean and range (min-max); dashed lines mark the medians.}
\label{fig:dataset_stats}
\end{figure*}

\begin{figure*}
\centering
\includegraphics[width=\textwidth]{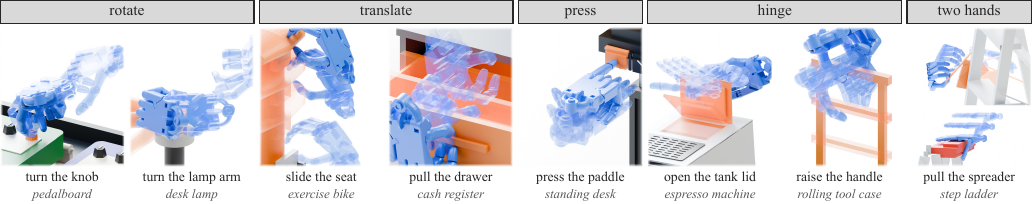}
\caption{\textbf{Episodes from \dataset.} One per interaction type and supercategory.
Hands in blue, the moving part in orange; fainter: the earlier moments (reaching, mid-motion); opaque: late manipulation. Two hands: the manipulating hand above the supporting hand, shown while it holds.}
\label{fig:dataset_gallery}
\end{figure*}

\subsubsection{Simulation feedback}
\label{sec:feedback}
The harness runs each motion program in physics simulation and reports the outcome to the agent.
The report gives the part's progress (Eq.~\ref{eq:task_progress}) after contact, during manipulation, and after release, which shows whether the program meets the success rule and, if not, in which phase it falls short.
Progress alone does not explain a failure, so the report also measures the interaction: the motion of the object's base, the force on parts other than the target, the share of contact force on the template's contact regions, and the wrist travel.
These measurements suggest a revision, \eg, base motion suggests a firmer hold on the object's body, and force on other parts suggests another contact candidate or template.
Fig.~\ref{fig:framework} shows an example of the first case: the first program stops at 46\% progress because the whole stand spins, and once the supporting hand wraps around the stand's pole instead of pinching a knob on it, the next program reaches the goal.
The agent stops once a program meets the success rule, and the simulation of this program is kept as the task's episode.
If the budget runs out first, the harness takes the program closest to the goal.

\subsection{The \dataset Dataset}
\label{sec:dataset}

Applying \method to 28,457 tasks generated from Articraft-10K, we construct \dataset, a dataset of 23,316 manipulation episodes (Fig.~\ref{fig:dataset_gallery}).
We keep an episode only if it meets the success rule (Sec.~\ref{sec:preprocessing}), which holds for 81.9\% of the attempted tasks.
Each episode records, at 200\,Hz, the joint states and link poses of the object and hands, the PD targets and gains, and every contact with its force and penetration.
Generation costs \$29,743 in total, or on average \$1.05 per attempted task.

\noindent\textbf{Objects and tasks.}
In Fig.~\ref{fig:dataset_stats}, we present statistics that characterize the dataset.
The episodes cover 7,914 objects from 240 categories in 15 supercategories (a), and 24.3\% of the episodes involve generic mechanisms, \ie, kinematic chains, linear stages, and joint modules.
The 13,727 distinct instructions use 14 action verbs (b), led by \emph{turn} (43\%), and 2,025 distinct part names; an instruction names only the part and the object's category, so objects of the same kind share it.
The target joints are revolute (61\%), prismatic (28\%) or continuous (11\%).
Revolute joints rotate by a median of 69$^\circ$ (mean 65$^\circ$, 3-241$^\circ$) and continuous joints mostly by a quarter turn (97\%) (e), while prismatic joints travel a median of 85\,mm (mean 111\,mm, 1.9-2,820\,mm) (f).
The peaks at 90$^\circ$ and 100\,mm are mostly the fixed amounts the tasks ask of knobs, arms and stages, and the one below 6\,mm is button presses.
Objects weigh from 8\,g to 35,699\,kg (median 8\,kg, mean 47\,kg) and measure 3.5\,cm to 20\,m along their largest side (median 0.76\,m) (g), from handheld devices to large machinery.

\noindent\textbf{Hands.}
The manipulating hand uses 22 of the 38 hand templates (Fig.~\ref{fig:dataset_stats}c), led by the prismatic two-finger grasp (28\%) and the tripod (25\%), and 15.9\% of the episodes use push postures instead of grasps.
How the hand acts depends on the joint (d): pushes make up 39\% of the prismatic episodes, mostly button presses, against 8\% of the revolute and 0.4\% of the continuous ones.
Since 51\% of the episodes involve mounted objects with a fixed base and only 3.8\% involve objects whose base must be held, a supporting hand also grasps the object's body in only 734 episodes (3.1\%).
\section{Experiments}
\label{sec:experiments}

In this section, we first describe the implementation details (Sec.~\ref{sec:implementation}) and introduce \bench, a benchmark of articulated manipulation tasks (Sec.~\ref{sec:benchmark}).
We then compare \method with baseline methods on this benchmark and analyze the contribution of its components (Sec.~\ref{sec:benchmark100}).
Finally, we demonstrate applications of \dataset, including pretraining for hand-object motion generation (Sec.~\ref{sec:motion_synthesis_application}).

\subsection{Implementation Details}
\label{sec:implementation}

We use Gemini-3.8-Flash~\cite{google2026gemini38flash} with medium reasoning effort for all experiments.
Each task is limited to a budget of 40 agent turns and an API cost of \$2.
The hand pose library contains 38 templates (Sec.~\ref{sec:hand_pose}), all shown in \appendixref{Fig.~A.3}{\cref{fig:supp_templates}}.
Motion programs run in Genesis~\cite{genesis2024} with floating Shadow Dexterous Hands (without forearm)~\cite{shadowrobot_hand} at a 200\,Hz control frequency.
The solver accepts a pose if its contact regions lie within 2\,mm of the surface with at most 5\,mm of penetration.
Screening uses a three-second joint-axis motion in the requested and two further orientations, and keeps poses that reach a progress of at least 30\%.
The two hands must not collide, and their wrists must be at most 1.5\,m apart.
Further details, including the agent's system prompt, are given in \appendixref{Appendices~B and~H}{Appendices~\ref{supp:harness} and~\ref{supp:prompts}}.

\subsection{\bench}
\label{sec:benchmark}

\noindent\textbf{Tasks.}
To evaluate manipulation synthesis, we construct \bench by curating 100 of the articulated manipulation tasks generated for \dataset (Sec.~\ref{sec:preprocessing}) to cover diverse categories, joints, goals, placements, and part sizes.
Each task specifies an asset and its placement in the scene, a target joint, an instruction, and a goal with an ending condition.
The tasks cover 70 assets; 57 revolute, 21 continuous, and 22 prismatic joints; 78 full-travel and 22 angular goals; and 71 freestanding and 29 mounted placements on desks, floors, walls, and ceilings.

\noindent\textbf{Metrics.}
We report the task success rate (SR) and the mean target-joint progress (Prog., Eq.~\ref{eq:task_progress}). Progress is clipped to 0-100\% and averaged over all tasks, counting 0\% when no trajectory is submitted.
A task succeeds when its goal is met under its ending condition: after the hand withdraws for a release, during the hold for a sustained hold, and at peak actuation for a transient actuation. Full-travel goals require a progress of at least 90\%, and angular goals an error within 10\% of the target.

\subsection{Results on \bench}
\label{sec:benchmark100}

\noindent\textbf{Comparison with baselines.}
\label{sec:benchmark_results}
We compare \method against three baselines,
(b1)-(b3) in Tab.~\ref{tab:ablation}, all scored with the benchmark's success rate. 
(b1) LLM keypoints + IK is direct LLM prediction without our harness: the same LLM as our agent, given the object and the task instruction, specifies the full interaction as sparse wrist and fingertip keypoints, which PyRoki~\cite{kim2025pyroki} converts into hand trajectories using inverse kinematics (IK).
(b2) GraspQP + ArtiGrasp uses a learned policy: the RL policy of ArtiGrasp~\cite{zhang2024artigrasp}, trained on ARCTIC~\cite{fan2023arctic}, takes a hand grasp from GraspQP~\cite{zurbrugg2025graspqp} as input and runs with MANO hands in RaiSim~\cite{hwangbo2018per}. As it supports only revolute and continuous joints, the 22 prismatic tasks count as failures with zero progress.
(b3) GraspQP + joint-axis motion replaces the policy with joint-axis motion: the hand executes a GraspQP grasp and then moves rigidly with the part (Sec.~\ref{sec:hand_pose}).
\method succeeds on 83\% of the tasks, nearly four times the strongest baseline (b3, 22\%), and raises mean progress from 31.5\% to 87.5\% (Tab.~\ref{tab:ablation}).
The baseline (b1) reaches only 5\%, which shows that, without the harness, the same LLM rarely produces successful interactions.
Baseline (b2) succeeds on only 4 of the 78 non-prismatic tasks, suggesting a domain gap: a policy learned from a small set of captured objects inherits their coverage, and extending it requires new interaction data.
In contrast, \method needs no training data, since the agent chooses contacts and motions for each object and task.
Even (b3) fails on most tasks, as its grasp ignores the task and its motion is fixed.

\begin{table}
\centering
\footnotesize
\setlength{\tabcolsep}{2.6pt}
\begin{tabular}{@{}llcccccc@{}}
\toprule
\multicolumn{2}{@{}l}{Method} & & & & & SR & Prog. \\
\midrule
\rowcolor{gray!15}\multicolumn{8}{@{}l}{\emph{Baselines}} \\
(b1) & LLM keypoints + IK & & & & & \phantom{0}5 & 12.7 \\
(b2) & \multicolumn{5}{l}{GraspQP~\cite{zurbrugg2025graspqp} + ArtiGrasp~\cite{zhang2024artigrasp}} & \phantom{0}4 & \phantom{0}7.2 \\
(b3) & \multicolumn{5}{l}{GraspQP~\cite{zurbrugg2025graspqp} + joint-axis motion} & 22 & 31.5 \\
\midrule
\rowcolor{gray!15}\multicolumn{2}{@{}l}{\emph{Ablations}} & Agent & Tmpl. & Motion & Sim. & & \\
(a1) & Template search          & $\times$ & $\checkmark$ & $\times$ & $\times$ & 17 & 29.4 \\
(a2) & Agent \& template        & $\checkmark$ & $\checkmark$ & $\times$ & $\times$ & 27 & 37.5 \\
(a3) & w/o simulation           & $\checkmark$ & $\checkmark$ & $\checkmark$ & $\times$ & 27 & 38.4 \\
(a4) & w/o template (keypoints) & $\checkmark$ & $\times$ & $\checkmark$ & $\checkmark$ & 42 & 44.1 \\
(a5) & w/o template (GraspQP)   & $\checkmark$ & \cite{zurbrugg2025graspqp} & $\checkmark$ & $\checkmark$ & 57 & 61.7 \\
(a6) & Two templates            & $\checkmark$ & 2 & $\checkmark$ & $\checkmark$ & 72 & 73.8 \\
(a7) & w/o motion planning      & $\checkmark$ & $\checkmark$ & $\times$ & $\checkmark$ & 71 & 80.0 \\
\midrule
\multicolumn{2}{@{}l}{\textbf{\method}} & $\checkmark$ & $\checkmark$ & $\checkmark$ & $\checkmark$ & \textbf{83} & \textbf{87.5} \\
\bottomrule
\end{tabular}
\caption{\textbf{Baselines and ablations on \bench} (100 tasks, Sec.~\ref{sec:benchmark}).
SR: success rate (\%); Prog.: mean final progress of the target joint (\%, Eq.~\ref{eq:task_progress}).
Agent: closed-loop LLM agent; Tmpl.: hand templates (2: one grasp and one push template); Motion: task-specific motion planning; Sim.: simulation feedback during planning.
Baselines and variants are described in Sec.~\ref{sec:benchmark100}.}
\label{tab:ablation}
\end{table}
\begin{figure*}[ht]
    \centering
    \includegraphics[width=\textwidth]{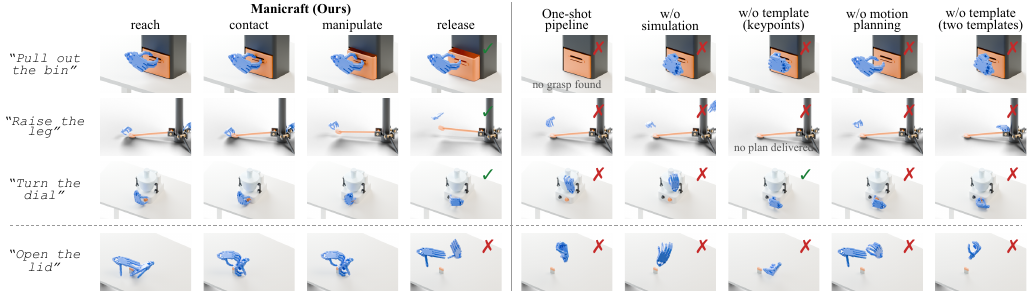}
    \caption{\textbf{Qualitative ablations.}
    \method is shown at reaching, contact, manipulation, and release; each ablation shows its last manipulation state or indicates that no trajectory was submitted.
    Hands are blue, moving parts orange; \cmark/\xmark: success or failure.
    All ablations fail on the bin and folding-leg tasks; on the dial, only w/o template (keypoints) also succeeds (\cmark), while w/o motion planning overshoots the target.
    Bottom: a failure case, where no method opens the lighter's lid (all \xmark).}
    \label{fig:qualitative_ablation}
\end{figure*}

\noindent\textbf{Component ablations.}
\label{sec:ablations}
The ablations, (a1)-(a7), remove components of \method (Sec.~\ref{sec:agentic_framework}).
(a1) Template search removes the agent, motion planning, and simulation feedback, executing the grasp found by exhaustive template search with joint-axis motion.
(a2) Agent \& template keeps the agent's choice of contacts and templates but uses joint-axis motion without simulation feedback.
(a3) w/o simulation skips hand pose screening and simulation feedback.
(a4) and (a5) w/o template place hands from agent-predicted wrist and fingertip keypoints via IK (a4) or with GraspQP grasps (a5).
(a6) Two templates keeps only the grasp and push templates used most often in \dataset, \ie, the prismatic 2-finger grasp and the 1-finger push (Fig.~\ref{fig:dataset_stats}c).
(a7) w/o motion planning replaces the agent's motion program with joint-axis motion.
Simulation feedback has the largest effect: without it, SR drops from 83\% to 27\%, with (a3) or without (a2) motion planning.
Hand templates have the second-largest effect: agent-predicted keypoints (a4) reach only 42\%, whereas two templates (a6) retain 72\%.
Motion planning adds 12 percentage points over joint-axis motion (a7, 71\%), which suffices for many tasks once suitable contacts are found.
With the same joint-axis motion and no feedback, template search (a1, 17\%) falls below the GraspQP baseline (b3, 22\%), and GraspQP grasps rise to 57\% within our system (a5), so the gain comes from the closed loop between agent and simulation rather than from the templates alone.
Fig.~\ref{fig:qualitative_ablation} (top three rows) shows typical failures: the ablations miss contact or stop short of the goal, and w/o motion planning (a7) overshoots the dial's angular target, which progress alone would not reveal.
These results support the premise of Sec.~\ref{sec:intro}: a motion program, like code, is validated by executing it, and given suitable abstractions, the agent uses simulation to correct failures that are difficult to anticipate when planning.

\noindent\textbf{Failure cases.}
\method fails on 17 of the 100 tasks, 8 of them on small, light objects or thin parts (\appendixref{Appendix~D.6}{Appendix~\ref{supp:failures}}).
A light object (0.06-0.15\,kg) moves with the hand unless its body is held, and a thin part, such as the lighter's lid in Fig.~\ref{fig:qualitative_ablation} (bottom), offers only a 12-28\,mm edge strip that the fingers slip off.

\subsection{Applications}
\label{sec:motion_synthesis_application}

\begin{table}
  \centering
  \scriptsize
  \setlength{\tabcolsep}{3pt}
  \begin{tabular*}{\columnwidth}{@{\extracolsep{\fill}}lccccc@{}}
    \toprule
    \rowcolor{gray!15}[0pt][\tabcolsep]\multicolumn{6}{@{}l}{\textbf{(a) BimArt}~\cite{zhang2025bimart}: trajectory-conditioned motion on \textit{ARCTIC test set}} \\
    Init. & MM (cm)$\uparrow$ & Accel (cm/s$^2$)$\downarrow$ & Pen (\%)$\downarrow$ & Con (\%)$\uparrow$ & Art (\%)$\uparrow$ \\
    \midrule
    Random & 8.32 & 0.196 & 1.77 & 99.20 & 94.93 \\
    Ours & \textbf{8.92} & \textbf{0.182} & \textbf{1.06} & \textbf{99.35} & \textbf{95.85} \\
    \bottomrule
  \end{tabular*}

  \vspace{6pt}
  \begin{tabular*}{\columnwidth}{@{\extracolsep{\fill}}lcccccc@{}}
    \toprule
    \rowcolor{gray!15}[0pt][\tabcolsep]\multicolumn{7}{@{}l}{\textbf{(b) Text2HOI}~\cite{cha2024text2hoi}: text-conditioned motion on \textit{ARCTIC test set}} \\
    Init. & Acc (\%)$\uparrow$ & FID$\downarrow$ & Div$\rightarrow$ & MM$\uparrow$ & Realism (\%)$\uparrow$ & Con (\%)$\rightarrow$ \\
    \midrule
    Random & 83.5{\tiny$\pm$0.7} & 118.1{\tiny$\pm$2.0} & 30.9{\tiny$\pm$0.2} & 9.65{\tiny$\pm$0.04} & 64.1{\tiny$\pm$0.3} & 90.4{\tiny$\pm$0.2} \\
    Ours & \textbf{88.4}{\tiny$\pm$0.4} & \textbf{99.1}{\tiny$\pm$2.4} & \textbf{31.1}{\tiny$\pm$0.2} & \textbf{12.78}{\tiny$\pm$0.07} & \textbf{66.7}{\tiny$\pm$0.4} & \textbf{93.4}{\tiny$\pm$0.2} \\
    \bottomrule
  \end{tabular*}
    \caption{\textbf{Improving hand-object motion generation tasks with \dataset pretraining.}
  Each model is trained on ARCTIC~\cite{fan2023arctic} with its released training protocol, from random initialization (Random) or after pretraining on \dataset (Ours).
  (a)~BimArt~\cite{zhang2025bimart} after refinement, with only the motion model pretrained. MM, multimodality over hand vertices; Accel, acceleration; Pen, frames with penetration beyond 1\,cm; Con, frames with contact; Art, contact with the moving part during articulation.
  (b)~Text2HOI~\cite{cha2024text2hoi} on ARCTIC test subject (337 samples), mean and 95\% confidence interval over 20 evaluation runs, as in Text2HOI. Acc, top-3 action accuracy; MM, multimodality; Realism, frames without penetration beyond 1\,cm; $\rightarrow$, closer to the ground truth (Div: 32.1, Con: 93.9) is better.
  }
  \label{tab:main}
\end{table}

\begin{figure}
    \centering
    \includegraphics[width=\columnwidth]{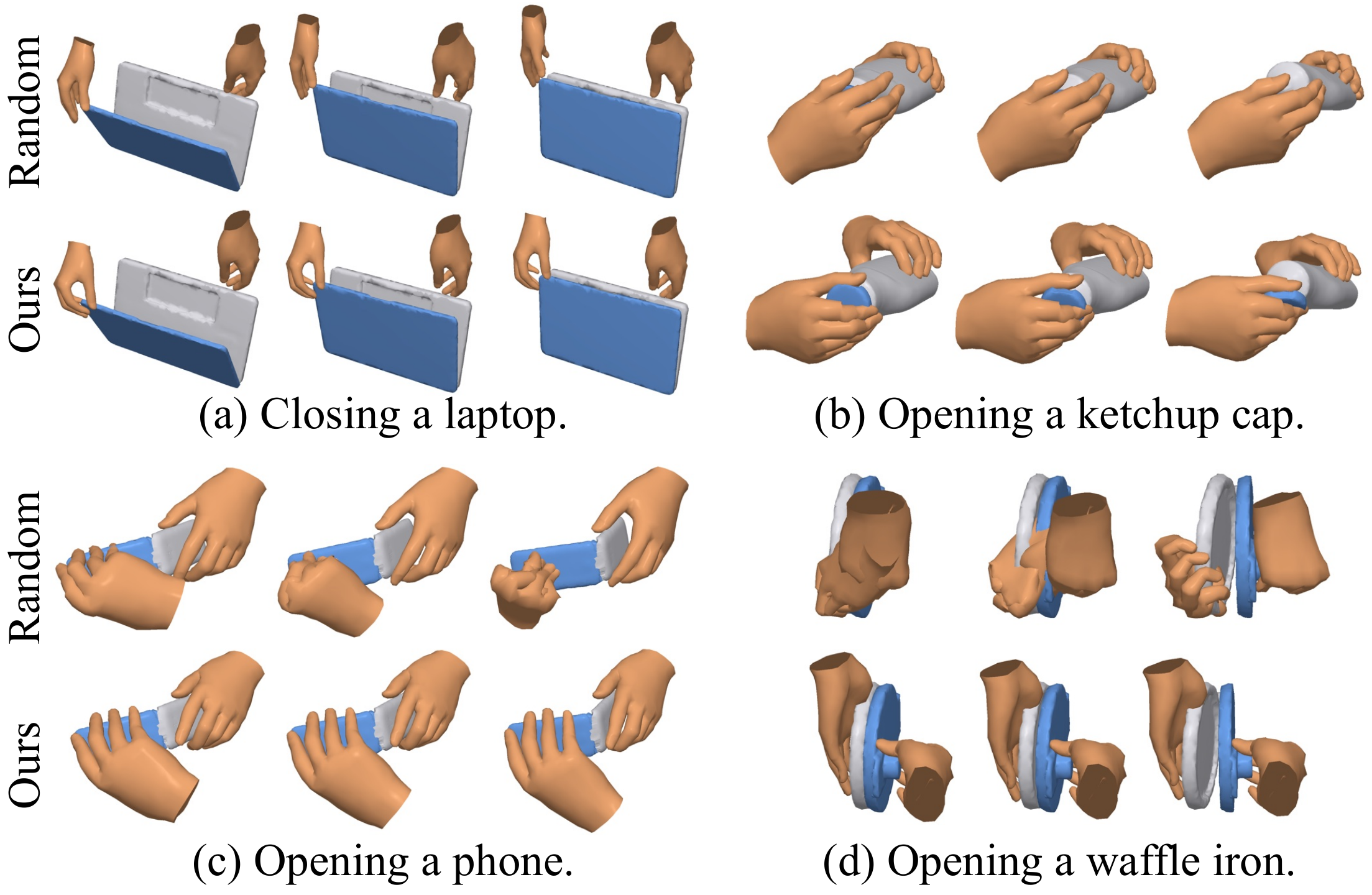}
    \caption{\textbf{Qualitative results on ARCTIC.}
    BimArt trained from random initialization (Random) vs.\ with \method pretraining (Ours), after refinement; moving parts are blue.
    }
    \label{fig:bimart-qual-vis}
\end{figure}

\noindent\textbf{Hand-object motion generation.}
To demonstrate the utility of \dataset, we use it to pretrain two hand-object motion generation models: BimArt~\cite{zhang2025bimart}, which generates bimanual hand motion from an articulated object's trajectory, and Text2HOI~\cite{cha2024text2hoi}, which generates hand and object motion from text.
We retarget these episodes to MANO by fitting it to the Shadow hand's joints and fingertips with smoothness terms, then correcting its contact with the object following ARCTIC's contact cleaning~\cite{fan2023arctic}, and use their task instructions as text prompts for Text2HOI. Each model is then finetuned on ARCTIC~\cite{fan2023arctic} with its released training protocol and compared with the same model trained from random initialization (Tab.~\ref{tab:main}).
We pretrain BimArt's motion model for 535K steps and Text2HOI for 150K steps, and evaluate on the ARCTIC test set.
Pretraining yields smoother motion with less penetration: acceleration drops from 0.196 to 0.182 and penetration from 1.77\% to 1.06\%. The other metrics also improve, and Fig.~\ref{fig:bimart-qual-vis} shows better contact placement and fewer abrupt hand deformations.
Pretraining also benefits text-conditioned generation: for Text2HOI, it improves all metrics, raising top-3 action accuracy from 83.5\% to 88.4\%, multimodality from 9.65 to 12.78, and penetration-free frames from 64.1\% to 66.7\%, and lowering FID from 118.1 to 99.1.
Beyond motion generation, \dataset could also support dexterous policy learning~\cite{rajeswaran2018learning,jiang2025dexmimicgen}, 3D hand-object reconstruction~\cite{hasson2019obman}, and hand animation~\cite{zhang2021manipnet}.

\section{Conclusion}
\label{sec:conclusion}
We presented \method, an agentic framework that synthesizes manipulation episodes for articulated objects. An LLM agent chooses contact candidates and hand templates and writes motion programs, while a harness turns these choices into precise hand poses and executable motions and tests them in simulation, so the agent can revise its choices until a program reaches the goal, without per-object demonstrations or annotated keypoints. Using \method, we construct \dataset, a dataset of 23,316 manipulation episodes over 7,914 objects from 240 categories.
Experiments show that \method outperforms baseline methods on \bench, that each of its components contributes, and that pretraining on \dataset data improves hand-object motion generation.

\smallskip
{ \small

\noindent\textbf{Acknowledgements.}
This work was granted access to the HPC resources of IDRIS under the allocations 2026-AD011017923, 2026-AD011013395R4 and 2026-AD011012269R5 made by GENCI.
The authors acknowledge the Institute of Information \& Communications Technology Planning \& Evaluation (IITP) grant funded by the Korean Government (MSIT) (No.~RS-2024-00457882, National AI Research Lab Project), and the Google Cloud Platform Credit Award enabling Gemini use.
}

{
    \small
    \bibliographystyle{ieeenat_fullname}
    \bibliography{main}
}

\clearpage
\renewcommand{\baselinestretch}{1}\selectfont   
{\noindent \large \bf {APPENDIX}}\\

\appendix

\renewcommand{\thefigure}{A.\arabic{figure}} 
\setcounter{figure}{0}
\renewcommand{\thetable}{A.\arabic{table}}
\setcounter{table}{0}

\addtocontents{toc}{\protect\setcounter{tocdepth}{2}}

\renewcommand{\topfraction}{0.99}
\renewcommand{\bottomfraction}{0.99}
\renewcommand{\dbltopfraction}{0.99}
\renewcommand{\textfraction}{0.01}
\renewcommand{\floatpagefraction}{0.8}
\renewcommand{\dblfloatpagefraction}{0.8}
\makeatletter
\setlength{\@fptop}{0pt}\setlength{\@fpbot}{0pt plus 1fil}
\setlength{\@dblfptop}{0pt}\setlength{\@dblfpbot}{0pt plus 1fil}
\makeatother

\noindent\textbf{Overview.}
This appendix gives further details and results on the tasks and object assets (Sec.~\ref{supp:assets}, \appendixref{Sec.~3.1}{\cref{sec:preprocessing}} of the main paper), the harness (Sec.~\ref{supp:harness}, \appendixref{Secs.~3.2 and~4.1}{\cref{sec:agentic_framework,sec:implementation}} of the main paper), \dataset and its physical plausibility (Secs.~\ref{supp:dataset} and~\ref{supp:gallery}, \appendixref{Sec.~3.3}{\cref{sec:dataset}} of the main paper), \bench with simulation budgets and a harder task set (Sec.~\ref{supp:bench}, \appendixref{Secs.~4.2 and~4.3}{\cref{sec:benchmark,sec:benchmark100}} of the main paper), and motion generation (Sec.~\ref{supp:motiongen}, \appendixref{Sec.~4.4}{\cref{sec:motion_synthesis_application}} of the main paper).
Finally, Sec.~\ref{supp:future} outlines future work, and Sec.~\ref{supp:prompts} gives the prompts of the agent, the asset annotation, and the selection of the harder task set.

\noindent\textbf{Supplementary video.}
\appendixref{We also provide a video that shows}{Our project page\footnote{\url{https://manicraft-agent.github.io}} provides a video that shows}
(1)~episodes of \dataset by interaction type,
(2)~diverse episodes that \method generates for the same task (Sec.~\ref{supp:diverse}),
(3)~\method and its ablations (\appendixref{Fig.~6}{\cref{fig:qualitative_ablation}} of the main paper),
(4)~the intermediate attempts of \method on tasks it solves, and
(5)~failure cases with their causes (Sec.~\ref{supp:failures}).

\setcounter{tocdepth}{-1}
\renewcommand{\numberline}[1]{#1\quad}
\tableofcontents


\section{Articulated 3D Asset Preparation and Task Generation}
\label{supp:assets}

\appendixref{Section~3.1}{\Cref{sec:preprocessing}} of the main paper prepares each Articraft-10K asset~\cite{zhou2026articraft} for physics simulation with a single LLM annotation and generates tasks from these annotations.
We detail the annotation and the derived physical properties in Sec.~\ref{supp:annotation}, and the task generation in Sec.~\ref{supp:tasks}.

\subsection{Asset Annotation and Physical Properties}
\label{supp:annotation}

An asset is prepared in three steps: an LLM query annotates it, rules derive its masses and joint dynamics, and two precomputations give the force required to move each part and whether a freestanding object's base must be held.

\noindent\textbf{Asset annotation.}
To prepare each Articraft-10K asset for physics simulation, we annotate it with a single query to Gemini-3.8-Flash~\cite{google2026gemini38flash}, the same model as the agent.
The asset gives its geometry, part hierarchy, and joint parameters, so these are not predicted.
The query holds the asset's description, facts measured from its URDF (link sizes, material names, and each joint's type, range, and motion), and one image with two rendered views (512$\times$384 each).
It also holds a few annotated examples chosen for the asset's category and, as mass references, the measured masses of 50 real products~\cite{cai2026artisan}.
It returns the object's name, its orientation and support type, a material per part, a plausible range for the total mass, and, for each moving part, a name, a kind, and whether to manipulate it.
The support type is freestanding (on a desk, or standing or lying on the floor) or mounted (on a tabletop, in a table inset, or on a wall, the floor, or the ceiling).
Listing~\ref{lst:annotation} gives the query's instructions.

\noindent\textbf{Mass and inertia.}
The simulator needs each link's mass, center of mass, and inertia.
We first compute them from the link's collision geometry and the density of its annotated material, with a set wall thickness per material for thin walls.
We then fit the total mass to the predicted range: a total outside it is brought to the nearer bound by scaling only the non-moving links, so the moving parts keep the mass computed from their geometry.

\noindent\textbf{Mass accuracy.}
To evaluate our mass estimates, we use the 50 real products with measured masses on which Artisan~\cite{cai2026artisan} evaluates mass; it reports none for Articraft~\cite{zhou2026articraft}, in which masses are optional.
We annotate each product's 3D model like an Articraft-10K asset, with the same query and mass computation, from Artisan's description, \ie, its category and overall dimensions.
As the query lists these products as mass references (Listing~\ref{lst:annotation}), we remove from it, for each product, every reference of a related category, \eg, all four TV stands for a TV stand, and any mention of them in the examples, so the product is treated like an asset whose category has no reference.
Tab.~\ref{tab:supp_mass} reports Artisan's metrics on the total mass: the minimum ratio error (MnRE), \ie, the mean of $\min(r, 1/r)$ with $r$ the ratio of the estimated to the true mass, and the absolute and percentage errors (ADE and APE).
Our fitted masses are comparable to Artisan's and far more accurate than the geometry-based estimates.

\begin{table}[t]
\centering
\small
\setlength{\tabcolsep}{3pt}
\tabzebra
\begin{tabular}{@{}lccc@{}}
\toprule
Mass estimate & MnRE $\uparrow$ & ADE (kg) $\downarrow$ & APE $\downarrow$ \\
\midrule
Artisan~\cite{cai2026artisan} (GPT-6 Astra) & 0.773 & 5.86 & 0.260 \\
\midrule
Geometry-based estimate & 0.654{\scriptsize$\pm$.007} & 9.55{\scriptsize$\pm$.49} & 0.644{\scriptsize$\pm$.047} \\
\textbf{Fitted to predicted range} & 0.766{\scriptsize$\pm$.004} & 5.32{\scriptsize$\pm$.16} & 0.292{\scriptsize$\pm$.012} \\
\bottomrule
\end{tabular}
\caption{\textbf{Mass accuracy} on Artisan's 50 real products. Artisan (its Tab.~2) generates an asset from the category, dimensions, and a reference image. We annotate the product's 3D model with the same Gemini-3.8-Flash query and mass computation as the Articraft-10K assets. Our two rows: mean $\pm$ std.\ over three runs.}
\label{tab:supp_mass}
\end{table}

\noindent\textbf{Joint dynamics.}
The simulator also needs joint friction and damping, which we set from these masses by rule.
Friction is set from the largest gravity load on the joint over its range, with minimums for runners, bearings, and detents.
The damping coefficient is 2\,s$^{-1}$ times the part's inertia about a hinge axis, or times its mass along a slide.
Push buttons with up to 8\,mm of travel receive a return spring.

\noindent\textbf{Required force.}
Each contact candidate's description gives the force required to move the part (\appendixref{Sec.~3.2.1}{\cref{sec:hand_pose}} of the main paper).
It is derived from the part's quasi-static effort, \ie, force or torque: at 11 samples along the range, we take the joint friction minus the generalized gravity force along the motion, clip it at zero, and keep the maximum.
On a rotary joint, the force is this effort divided by the candidate's lever arm, taken as at least 1\,cm; on a prismatic joint, it is the effort itself.
The description gives it in newtons, \eg, ``needs about 1.8\,N'', with one of five phrases: a light touch below 0.5\,N, a fingertip pull below 3\,N, a firm grip below 15\,N, a strong pull below 40\,N, and the whole hand above that.

\noindent\textbf{Base-hold label.}
For a freestanding object, a static check gives the \emph{base-hold label} in $H_0$: whether the base must be held while the target part moves (\emph{must}, \emph{should}, or \emph{none}).
Mounted objects, with a fixed base, need no label.
We push the part along its joint with increasing effort and find the smallest effort at which the base slides, lifts, spins, or tips about an edge of its footprint.
The label is \emph{must} if the object's center of mass leaves its footprint as the part moves, or if the smallest effort that moves the part, including gravity, joint friction, and the damping at the speed that covers the range in 2\,s, already moves the base.
The label is \emph{none} if the base withstands 20\,N on a prismatic part or at the largest lever arm of a hinged part longer than 5\,cm, or a torque of 0.3\,N\,m on a knob.
It must do so in two settings: a friction coefficient of 0.5, the full mass, and the median contact point; and a friction coefficient of 0.3, half the mass, and the 10th-percentile contact point.
Otherwise, it is \emph{should}.

\subsection{Task Generation}
\label{supp:tasks}

\begin{figure}[t]
\centering
\includegraphics[width=\columnwidth]{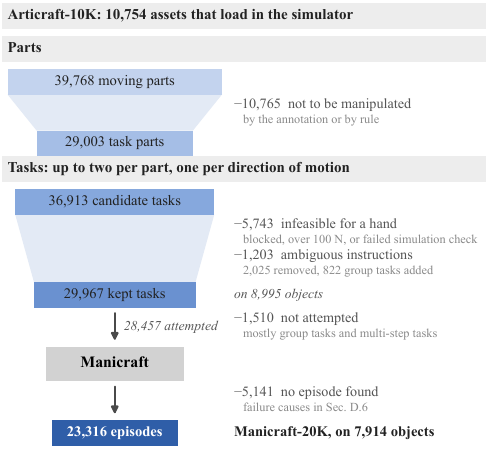}
\caption{\textbf{Task generation}, from the assets of Articraft-10K to the episodes of \dataset. Bar widths are proportional to the counts. Removals are grouped by reason, and each item is counted at the first filter that removes it.}
\label{fig:supp_funnel}
\end{figure}

From the annotations, we generate tasks by rules, which select the parts, set each task's direction, goal, and ending condition, write its instruction, and filter the results.
Fig.~\ref{fig:supp_funnel} gives the number of parts and tasks at each step.

\noindent\textbf{Task parts.}
Tasks are generated only for \emph{task parts}.
A moving part becomes one if the annotation marks it for manipulation, which excludes free-spinning or rolling parts and motors.
Rules further exclude parts whose tip moves less than 3\,mm and parts more than 2\,m above the ground.

\noindent\textbf{Directions and goals.}
A task part yields one task per direction in which at least 30\% of its range lies ahead of its initial value.
The goal depends on the part's kind.
Knobs and rotary parts receive a quarter turn (90\textdegree), and arms, sliders, and similar parts 90\textdegree\ or 10\,cm when their range allows; we call both \emph{fixed-amount goals}.
All other parts receive a \emph{full-travel goal}: the end of the range, or one full turn on a continuous joint.
A full-travel goal is met at a progress (\appendixref{Eq.~(1)}{\cref{eq:task_progress}} of the main paper) of at least 90\%, and a fixed-amount goal between 90\% and 110\%.
On \bench, the 22 fixed-amount goals are the angular goals in \appendixref{Sec.~4.2}{\cref{sec:benchmark}} of the main paper.

\noindent\textbf{Ending conditions.}
The ending condition sets when the success rule is checked (\appendixref{Sec.~3.1}{\cref{sec:preprocessing}} of the main paper).
Buttons, pedals, and sliding switches use \emph{transient actuation}, checked at peak actuation.
Parts that stay where they are left use \emph{release}, checked after the hand withdraws, and parts that fall back use \emph{sustained hold}, checked during the hold.

\noindent\textbf{Instructions.}
Each instruction states its task by filling a sentence pattern with one of 14 verbs and the object and part names, \eg, ``Turn the leftmost toggle lever on the fidget toy fully counterclockwise''.
When several parts share a name, a position-based name tells them apart, \eg, ``the second \ldots\ from the left''.
Parts that cannot be told apart form one \emph{group task}, \eg, ``Press one of the \ldots''.

\noindent\textbf{Filters.}
A task is dropped if its part has no unique name, if moving the part needs more than 100\,N, or if the part is blocked, \ie, no fingertip can reach it or its swept volume penetrates another part by more than 2\,mm.
A task whose instruction duplicates that of another task on the same object is dropped.
Finally, a simulation check drops a task if its part does not meet the success rule when a controller drives it directly, with the object fixed, no hand, and at most 100\,N at the part (or the corresponding torque on a rotary joint).

\section{\method Implementation Details}
\label{supp:harness}

\appendixref{Section~3.2}{\Cref{sec:agentic_framework}} of the main paper describes the harness's three tools: hand pose placement, motion programs, and simulation feedback.
We detail the interaction history and tool calls (Sec.~\ref{supp:history}), the three tools (Secs.~\ref{supp:placement}--\ref{supp:feedback}), the simulation setup (Sec.~\ref{supp:sim}), and LLM calls and runtime (Sec.~\ref{supp:budgets}).

\subsection{Interaction History and Tool Calls}
\label{supp:history}

\noindent\textbf{Interaction plan and history.}
The agent starts by writing the interaction plan, which also names the contact candidates to try first.
For planning, the agent can also query the part's motion, computed kinematically, and keep notes.
Every report ends with a summary of the evidence so far: the hand poses and programs tried with their outcomes, the untried candidates, the agent's notes, and the remaining budgets.

\noindent\textbf{Tool calls.}
The agent issues each tool call $a_k$ as a function call of the LLM's API.
Tab.~\ref{tab:supp_agent_tools} lists the ten functions, grouped by the part of the harness they serve: five call the three tools, and the other five write the interaction plan, query the part's motion and its contact candidates, add notes, and finish the task.
Listings~\ref{lst:system} and~\ref{lst:tools} (Sec.~\ref{supp:prompts}) give the agent's system prompt and the function definitions.

\begin{table*}[t]
\centering
\small
\setlength{\tabcolsep}{4pt}
\tabzebra
\begin{tabular}{@{}lP{0.68\textwidth}@{}}
\toprule
Function & Description \\
\midrule
\tabgroup{2}{\emph{Interaction plan and history} (\appendixref{Sec.~3.2}{\cref{sec:agentic_framework}} of the main paper, Sec.~\ref{supp:history})}
\texttt{set\_interaction\_plan} & Writes or revises the interaction plan; required before the first hand pose \\
\texttt{query\_part\_motion} & Checks kinematically, without a hand, whether each part can be reached and travels to its target value \\
\texttt{query\_contact\_candidates} & Returns the full geometry of the part's contact candidates ($H_0$ holds a compact form) \\
\texttt{add\_note} & Adds a note to the summary that ends every report \\
\texttt{finish} & Submits the final motion program and ends the task \\
\tabgroup{2}{\emph{Hand pose placement} (\appendixref{Sec.~3.2.1}{\cref{sec:hand_pose}} of the main paper, Sec.~\ref{supp:placement})}
\texttt{place\_hand\_poses} & Fits and screens hand poses for the manipulating hand or both hands \\
\texttt{add\_supporting\_hand} & Adds a supporting-hand pose to a placed hand pose \\
\tabgroup{2}{\emph{Motion programs} (\appendixref{Sec.~3.2.2}{\cref{sec:motion}} of the main paper, Sec.~\ref{supp:programs})}
\texttt{write\_motion\_program} & Compiles a motion program for a placed hand pose \\
\tabgroup{2}{\emph{Simulation feedback} (\appendixref{Sec.~3.2.3}{\cref{sec:feedback}} of the main paper, Sec.~\ref{supp:feedback})}
\texttt{test\_programs} & Tests programs in parallel in simulation, from the final approach to the part \\
\texttt{simulate\_episode} & Simulates one program from the hand's initial pose, as the final episode does \\
\bottomrule
\end{tabular}
\caption{\textbf{The agent's function calls}, grouped by the part of the harness they serve. Five functions call the three tools in \appendixref{Sec.~3.2}{\cref{sec:agentic_framework}} of the main paper. All calls count against the agent's budgets (\appendixref{Sec.~4.1}{\cref{sec:implementation}} of the main paper).}
\label{tab:supp_agent_tools}
\end{table*}

\subsection{Hand Pose Placement}
\label{supp:placement}

Hand pose placement (\appendixref{Sec.~3.2.1}{\cref{sec:hand_pose}} of the main paper) fits a hand template chosen by the agent to a contact candidate on the part.
We detail the contact candidates and the rendered views, the template library, the fitting, and the screening.

\noindent\textbf{Contact candidates.}
Contact candidates are computed from the target part's geometry, with at most eight per part.
Each has a contact type (pinch, edge grip, twist, hook, or push), a point on the part, and an approach direction along the outward normal of the approached face.
A pinch also has a pinch axis.
A candidate is kept only if a fingertip can reach its point unobstructed along the approach direction.
\emph{Support locations} on the object's body are proposed in the same way for the supporting hand.

\begin{figure*}[t]
\centering
\includegraphics[width=\textwidth]{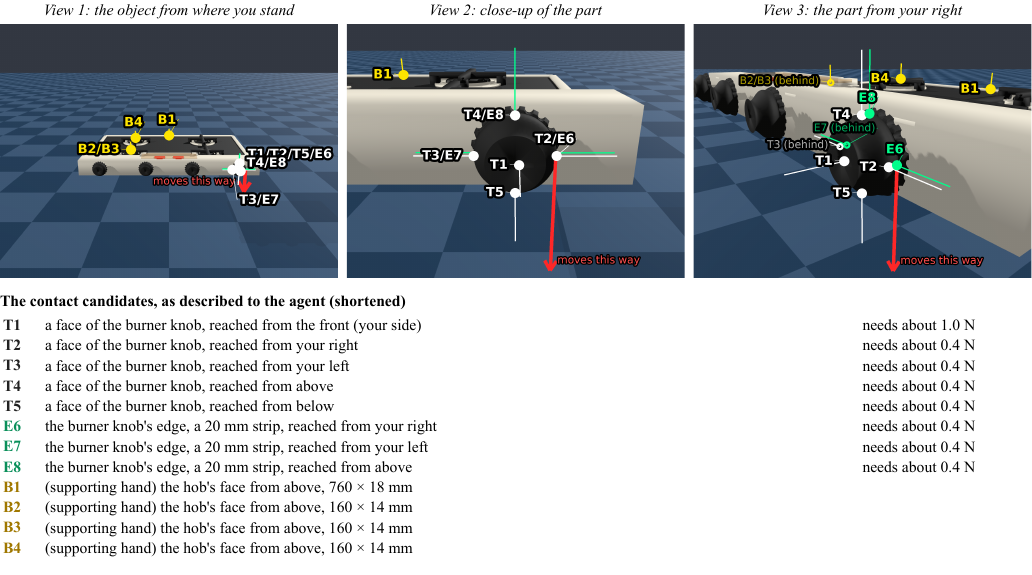}
\caption{\textbf{Rendered views in the initial history $H_0$}, for the \bench task ``Turn the rightmost burner knob on the hob a quarter turn clockwise.'' Top: the three views given to the agent, re-rendered at higher resolution. The contact candidates are labeled dots colored by contact type (filled: visible; hollow: occluded), each with a line along its approach direction, and a red arrow shows the part's motion. Bottom: the candidates' descriptions as given to the agent (shortened). For the manipulating hand, T1--T5 are twists, and E6--E8 are edge grips on the knob's 20\,mm edge strip; for the supporting hand, B1--B4 are support locations on the hob.}
\label{fig:supp_views}
\end{figure*}

\noindent\textbf{Rendered views.}
The three rendered views (Fig.~\ref{fig:supp_views}, 768$\times$576, 45\textdegree\ field of view) show the whole object from the agent's viewpoint, a close-up of the part, and the part from the right of that viewpoint.
Each candidate is drawn as a labeled dot colored by its contact type, filled if visible and hollow if occluded, with a 4\,cm line along its approach direction.
A red arrow shows the part's motion.

\begin{figure*}[ht]
\centering
\includegraphics[width=\textwidth,height=\textheight,keepaspectratio]{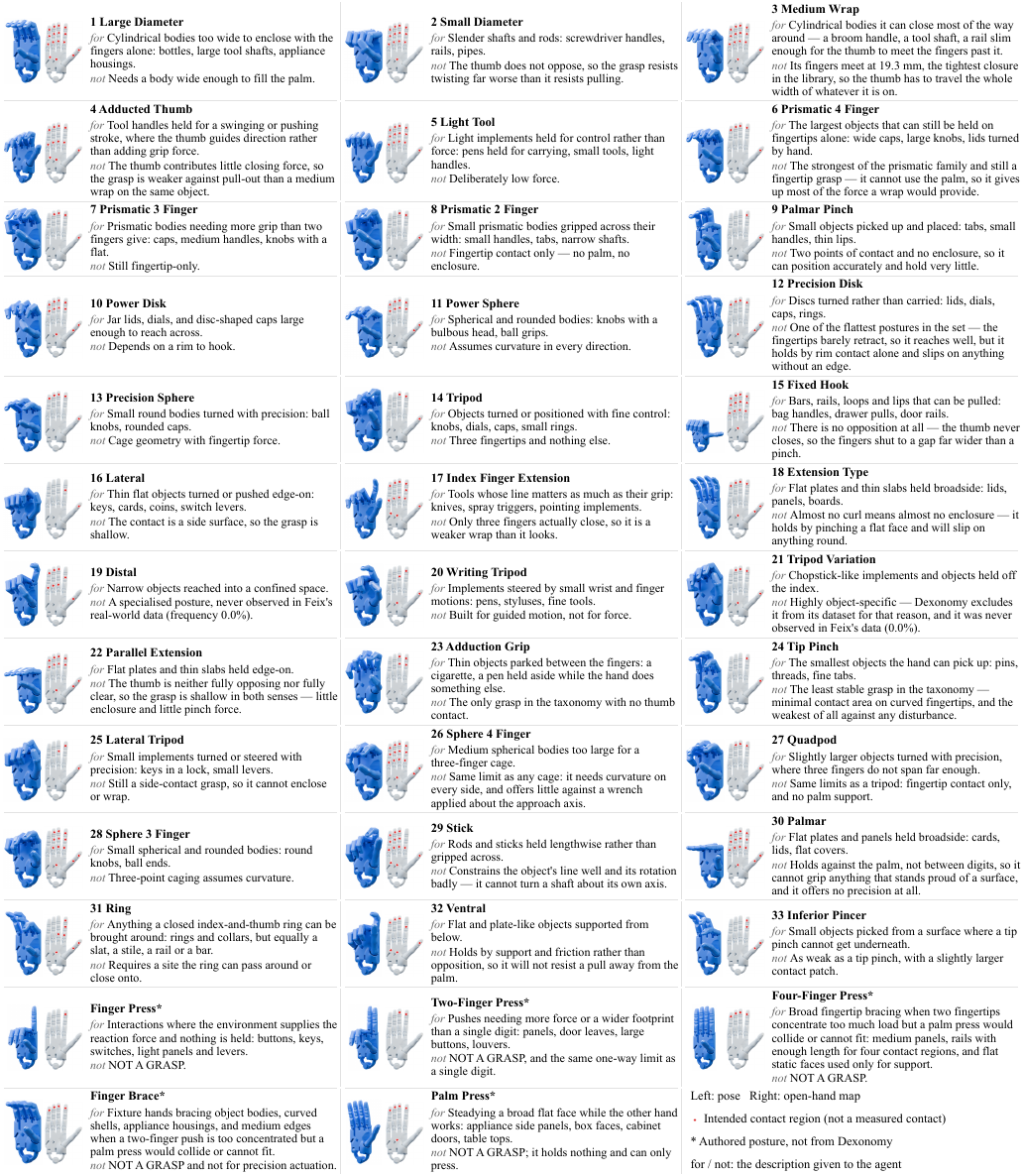}
\caption{\textbf{All 38 hand templates.} For each template: its canonical configuration (left), its intended contact regions on an open-hand map (right, red), and the description given to the agent, \ie, what it is for and what it is not for. The 33 grasps follow the GRASP taxonomy~\cite{feix2016grasp}, posed by Dexonomy~\cite{chen2025dexonomy}; the five pressing postures we add are marked *. 
}
\label{fig:supp_templates}
\end{figure*}

\noindent\textbf{Hand templates.}
The library contains the 33 grasp types of the GRASP taxonomy~\cite{feix2016grasp}, posed for the Shadow hand by Dexonomy~\cite{chen2025dexonomy}, and five pressing postures: a finger press, a two-finger press, a four-finger press, a finger brace, and a palm press (Fig.~\ref{fig:supp_templates}; \appendixref{Fig.~4c}{\cref{fig:dataset_stats}c} of the main paper names the presses and the brace by their number of fingers, \eg, the finger press is the 1-finger push).
For each contact candidate, the harness suggests templates (Tab.~\ref{tab:supp_suggest}): grasps by contact type and presses by the size of the pushed face.

\begin{table}[t]
\centering
\small
\setlength{\tabcolsep}{3pt}
\tabzebra
\begin{tabular}{@{}P{0.31\columnwidth}P{0.65\columnwidth}@{}}
\toprule
Contact candidate & Suggested templates, in order \\
\midrule
\tabgroup{2}{\emph{Grasps, by contact type}}
Pinch of a part turned like a key & \tpl{Tripod}, \tpl{Prismatic 2-finger}, \tpl{Quadpod}, \tpl{Inferior pincer}, \tpl{Tip pinch} \\
Hook & \tpl{Ring}, \tpl{Fixed hook} \\
Other pinch or edge grip & \tpl{Tripod}, \tpl{Prismatic 2-finger}, \tpl{Prismatic 3-finger}, \tpl{Inferior pincer}, \tpl{Prismatic 4-finger}, \tpl{Quadpod}, \tpl{Tip pinch} \\
Twist from the part's end & \tpl{Precision disk}, \tpl{Precision sphere}, \tpl{Tripod}, \tpl{Sphere 3-finger}, \tpl{Power disk} \\
Twist from the part's side & \tpl{Prismatic 2-finger}, \tpl{Tripod}, \tpl{Prismatic 3-finger}, \tpl{Tip pinch} \\
\tabgroup{2}{\emph{Presses, by the size of the pushed face}}
Both sides $\geq$80\,mm & \tpl{Palm press}, \tpl{Four-finger press}, \tpl{Two-finger press} \\
One side $\geq$80\,mm & \tpl{Four-finger press}, \tpl{Two-finger press}, \tpl{Finger press} \\
Smaller side $\geq$30\,mm & \tpl{Two-finger press}, \tpl{Finger press} \\
Smaller faces & \tpl{Finger press}, \tpl{Two-finger press} \\
\bottomrule
\end{tabular}
\caption{\textbf{Templates suggested for each contact candidate.} The agent may choose any of the 38 templates.}
\label{tab:supp_suggest}
\end{table}

\noindent\textbf{Fitting.}
A request gives a template and either a contact candidate or a point on the part with the face to approach from.
Before fitting, an \emph{approach check} tests whether the hand can reach the chosen candidate without hitting another part, on the visual geometry with each concave mesh as its convex hull, so a blocked request is refused without an LLM call.
A separate call to the agent's LLM places the template's intended contact regions at points on the part near the chosen candidate, and sets the hand's orientation.
The solver then aligns these regions with their targets by a closed-form rigid fit of the wrist and closes each finger within 10\% of its joint range, so the pose keeps the template's hand shape.
It accepts the pose if its contact regions lie within 2\,mm of the surface with at most 5\,mm of penetration, the thumb opposes the fingers in a grasp, and at least one of 200 sampled approach directions is collision-free.
Otherwise, it searches wrist rotations of 30\textdegree\ to 180\textdegree\ and translations of 5 to 30\,mm.
For a rejected pose, the report states why and how far the contact regions moved from their targets.

\noindent\textbf{Screening.}
A fitted pose may fail to move the part, so the harness screens each pose of the manipulating hand with a three-second joint-axis motion in its requested and two further orientations, with the base both free and fixed; each simulation is a \emph{screening run}.
Joint-axis motion drives the part toward the goal by grasp-following, or by pressing for a pressing posture.
It closes the hand in 0.5\,s, dwells for 0.5\,s, follows the task's ending condition, and retreats 30\,mm.
If no orientation moves the part to its goal, the harness also screens the other suggested templates at the same candidate, with either hand and in two orientations.
The poses that the harness adds in this way, the \emph{harness-screened poses}, need no LLM call.
Poses that the solver accepts, or whose screening run reaches a progress of at least 30\% with the base free, are reported to the agent, with these runs as ready-to-use motion programs, the \emph{screening programs}.

\subsection{Motion Programs}
\label{supp:programs}

A motion program (\appendixref{Sec.~3.2.2}{\cref{sec:motion}} of the main paper) sets a placed hand pose's motion in four phases, reaching, contact, manipulation, and release, through the fields of Tab.~\ref{tab:supp_program}.
The harness compiles the program into wrist and finger targets at 200\,Hz and, within seconds, rejects a program that collides with the scene.
At run time, the harness re-plans the manipulation from the state measured after contact.
When grasp-following ends with the part still held but short of its goal, the hand keeps following the part toward the goal for up to an extra 50\% of the travel.
A supporting hand holds on until the manipulation ends.

\begin{table}[t]
\centering
\small
\setlength{\tabcolsep}{3pt}
\tabzebra
\begin{tabular}{@{}P{0.2\columnwidth}P{0.76\columnwidth}@{}}
\toprule
Field & Meaning \\
\midrule
\tabgroup{2}{\emph{Reaching}}
Approach & Distance short of the hand pose at which the hand closes, in free space (mm) \\
\tabgroup{2}{\emph{Contact}}
Engage & Time (s) to move from there onto the part \\
\tabgroup{2}{\emph{Manipulation}}
Mode & Grasp-following (fraction of the travel), pressing (lead ahead of the surface, mm), or keyframes \\
Keyframes & Target progress and time, wrist behavior (follow, hold, turn, move), and per-region targets (with the part, hold, lift, slide) \\
Duration & Duration of the manipulation (s) \\
Stop & Optional stop at a given progress \\
Dwell & Final dwell (s) \\
\tabgroup{2}{\emph{Release}}
Release & Open while backing away, slide off along the joint axis, lift the contacts and back away, or keep holding \\
Retreat & Retreat distance after release (mm) \\
\bottomrule
\end{tabular}
\caption{\textbf{Fields of a motion program}, grouped by the phase they set (\appendixref{Sec.~3.2.2}{\cref{sec:motion}} of the main paper).}
\label{tab:supp_program}
\end{table}

\subsection{Simulation Feedback}
\label{supp:feedback}

Simulation feedback (\appendixref{Sec.~3.2.3}{\cref{sec:feedback}} of the main paper) runs motion programs in simulation in one of two forms and reports their outcome.
A \emph{program test} runs from the final approach to the part through the release and the hand's return, whereas a \emph{full-episode simulation} starts from the hand's initial pose, as the final episode does.
Program tests run in parallel.
In addition to the measurements in \appendixref{Sec.~3.2.3}{\cref{sec:feedback}} of the main paper, a report lists the hand links touching each part.
It reports base motion relative to the settled pose and compares it with a tolerance of 20\,mm of horizontal translation, 5\textdegree\ of rotation, and 10\,mm of lift-off of a footprint vertex.
A test showing base motion beyond this tolerance, or the base-hold label \emph{must}, lets the agent add a supporting hand later; otherwise, the agent must place the two hands together.

\subsection{Simulation Setup}
\label{supp:sim}

Screening, program tests, full-episode simulations, and the episodes of \dataset all run in the following setup.

\noindent\textbf{Physics.}
We simulate in Genesis 1.3.1~\cite{genesis2024} on its CPU backend, with Genesis's default Newton solver and five iterations of its no-slip friction pass. Objects collide through convex pieces, \ie, the URDF's primitives and a convex decomposition of each concave mesh (a median of 6 pieces per link), and fingertips through their meshes.
Contacts between a hand and the object or its support have Genesis's default friction coefficient of 1.0, and those between the object and its support 0.5.

\noindent\textbf{Hands.}
Each hand is a floating Shadow Dexterous Hand~\cite{shadowrobot_hand}, attached to the world by a free 6-DoF root.
Hands that a task does not use are removed from the scene.
The root must follow its commanded path while the object pushes back, so a stiff PD controller with gravity compensation drives its position.
Its stiffness $K_p = 8000$\,N/m keeps the tracking error small: a 10\,N reaction moves the root by 1.25\,mm, and the force reaches its limit of 100\,N per axis only at an error of 12.5\,mm.
Its damping $K_d = 320$\,N\,s/m limits overshoot: for the hand's mass $m$ in Shadow's model, the damping ratio $\zeta = K_d / (2\sqrt{K_p m})$ is close to critical, so the root overshoots its target by less than 1\%.
The root's orientation is set at each command and held by the same controller, limited to 15\,N\,m per axis.
The fingers, in contrast, must yield to the part rather than push through it, so each finger joint applies at most 2\,N\,m (5\,N\,m for the hand's two wrist joints).
Within this limit, the hand's joints are position-controlled with a stiffness of 80\,N\,m/rad and a damping of 0.57\,N\,m\,s/rad.
We scale the damping from our base gains (stiffness 8\,N\,m/rad, damping 0.18\,N\,m\,s/rad) with the square root of the stiffness ($0.57 = 0.18\sqrt{80/8}$), which keeps their damping ratio.

\noindent\textbf{Episodes.}
After release, the hand withdraws to a standoff beyond the object and returns to its initial pose.
Each episode records the joint states and link poses of the object and hands, the PD targets and gains, and every contact with its force and penetration.

\subsection{LLM Calls and Runtime}
\label{supp:budgets}

\noindent\textbf{LLM calls.}
The agent uses Gemini-3.8-Flash with medium reasoning effort through the Gemini API, with its default sampling and output limits.
An agent turn takes a median of 7.5\,s and averages 29K input and 1.2K output tokens.
A placement call, the separate LLM call of hand pose placement, takes a median of 100\,s, 12K input tokens, and 16K output tokens, mostly for reasoning.

\noindent\textbf{Runtime.}
Tab.~\ref{tab:supp_runtime} gives the wall-clock time of each part of a task on 20 tasks of \bench: 10 drawn at random from the tasks that \method solves in \appendixref{Tab.~2}{\cref{tab:ablation}} of the main paper, and 10 from those it fails.
The simulator runs on the CPU, and a GPU only renders the views of the initial history.
The tasks run five at a time on 40-core CPU nodes.
Screening uses worker processes that keep the simulator running and only reset the scene between runs, instead of restarting the process and compiling the simulator's kernels for each run.
These workers change only the speed: on the same machines, replaying the 137 hand pose calls of the run in \appendixref{Tab.~2}{\cref{tab:ablation}} of the main paper with and without them gives identical hand poses and screening runs.
For one hand pose, the solver takes a median of 88\,s, including its collision checks and, when needed, the search over wrist rotations and translations.
Hand pose calls take half of the time: each fits several hand poses and 
requests a median of 76 screenings, about half of which are refused before simulation because their motion cannot be built.
\begin{table}[ht]
\centering
\small
\setlength{\tabcolsep}{3pt}
\tabzebra[5]
\begin{tabular}{@{}lrrrr@{}}
\toprule
 & & \multicolumn{2}{c}{Time (min)} & \\
\cmidrule(lr){3-4}
Part of a task & Calls & per call & per task & Share \\
 & & (median) & (mean) & \\
\midrule
Plan, queries, notes, stop & 57 & 0.0 & 0.0 & 0\% \\
Hand poses & 32 & 9.2 & 15.2 & 50\% \\
Supporting hand pose & 14 & 7.4 & 4.9 & 16\% \\
Motion program & 117 & 0.0 & 0.2 & 1\% \\
Program test & 50 & 0.7 & 1.9 & 6\% \\
Full-episode simulation & 17 & 1.1 & 0.8 & 2\% \\
Agent turns & 287 & -- & 5.1 & 17\% \\
Other & -- & -- & 2.6 & 8\% \\
\midrule
\textbf{Whole task} & 20 & 22.5 & \textbf{30.7} & 100\% \\
\bottomrule
\end{tabular}

\caption{\textbf{Runtime of \method on \bench}, on 20 tasks. Wall-clock time of each part of a task. Per call: the median over calls. Per task: the time a task spends on each part, averaged over the tasks, so the rows add up to the mean whole task. A tool call includes its own LLM calls, \eg, the placement call of a hand pose; agent turns are the agent's own LLM calls. Other: preparing the task and evaluating its final program. Whole task: the median and mean over the tasks.}
\label{tab:supp_runtime}
\end{table}

\section{\dataset Details}
\label{supp:dataset}

\appendixref{Section~3.3}{\Cref{sec:dataset}} of the main paper presents \dataset, the episodes that \method generates for the tasks of Sec.~\ref{supp:tasks}.
We give its cost and yield (Sec.~\ref{supp:cost}), measure its physical plausibility and its sensitivity to physical parameters (Sec.~\ref{supp:physics}), estimate its quality by rating a random sample of its episodes (Sec.~\ref{supp:quality}), and show that \method can produce several distinct episodes of one task (Sec.~\ref{supp:diverse}); Sec.~\ref{supp:gallery} presents a gallery of its episodes.
\subsection{Cost and Yield}
\label{supp:cost}

\noindent\textbf{Cost.}
Generating \dataset costs \$29,743 in Gemini API calls at list prices.
Over the 28,457 attempted tasks, this is \$1.05 per task.
Of this total, the agent's turns cost \$14.3K, and the placement calls that place the templates' contact regions (Sec.~\ref{supp:budgets}) cost \$15.4K.
Asset annotation (Sec.~\ref{supp:annotation}), done once per asset before generation, costs \$322.
Summed over tasks, generation takes 17,317 hours of wall-clock time, 37\,min per attempted task on average.

\begin{figure}[ht]
\centering
\includegraphics[width=\columnwidth]{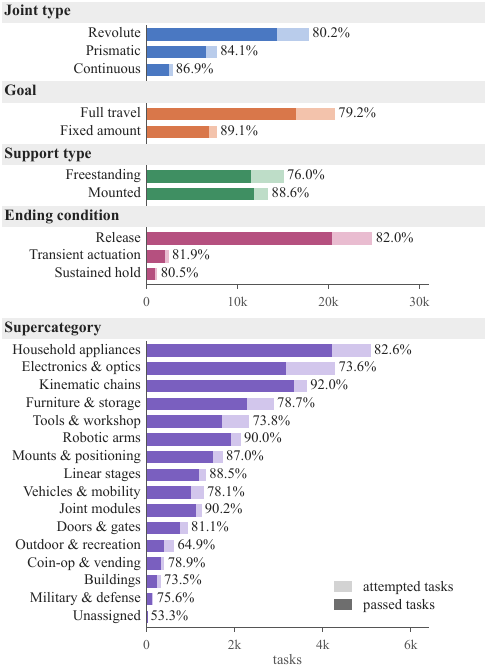}
\caption{\textbf{Yield of \dataset.} Attempted tasks (light) and passed tasks (dark; one episode each), by joint type, goal, support type, ending condition, and supercategory. The number after each bar is the yield, the share of attempted tasks that pass. The first four groups share one scale, and supercategories have their own. Overall, 81.9\% of the 28,457 attempted tasks pass.}
\label{fig:supp_yield}
\end{figure}

\noindent\textbf{Yield.}
Fig.~\ref{fig:supp_yield} gives the \emph{yield}, the share of attempted tasks that pass, \ie, produce an episode, by joint type, goal, support type, ending condition, and supercategory.
The yield is 80.2\% for revolute, 84.1\% for prismatic, and 86.9\% for continuous joints.
Tasks with fixed-amount goals pass more often than those with full-travel goals (89.1\% vs.\ 79.2\%).
Tasks on mounted objects pass more often than those on freestanding ones (88.6\% vs.\ 76.0\%), since their base is fixed.
The yield varies little with the ending condition (80.5--82.0\%).
Among the 15 supercategories, the yield is lowest for outdoor and recreation objects (64.9\%) and highest for kinematic chains (92.0\%), and it is 82.6\% for household appliances, the largest one.

\subsection{Physical Plausibility}
\label{supp:physics}
The success rule checks only the target part, so we also measure the interaction in all 23,316 episodes, from their recorded contacts and link poses.
\emph{Penetration} is small: the deepest hand-object penetration of an episode has a median of 0.9\,mm and a 90th percentile of 2.7\,mm, and it exceeds 5\,mm in 3.0\% of the episodes.
\emph{Contact} goes through the template: during manipulation, the template's contact regions carry all of the hand's contact force in 78\% of the episodes and 90\% of it on average.
\emph{Base motion} is mostly small: a freestanding object's base ends a median of 1.2\,mm and 0.15$^\circ$ from its settled pose.
At the end of the episode, base motion exceeds the translation or rotation limit of Sec.~\ref{supp:feedback} (20\,mm or 5$^\circ$) in 16.5\% of these episodes, which the harness reports to the agent but does not score.

\begin{figure*}[t]
\centering
\includegraphics[width=\textwidth]{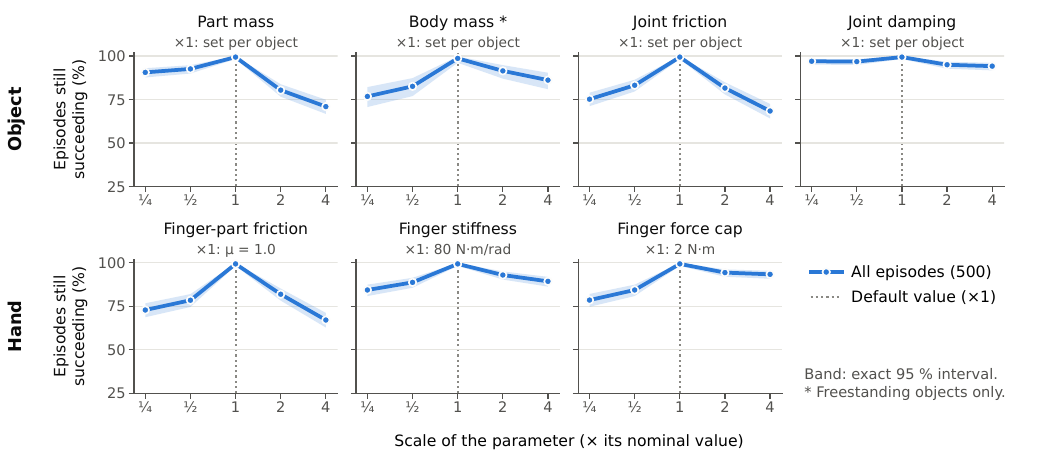}
\caption{\textbf{Sensitivity to physical parameters.} Share of 500 random episodes of \dataset whose replay still meets the success rule when one parameter of the object (top) or the hand (bottom) is scaled from its nominal value ($\times$1, dotted line). The object's parameters are set per object (Sec.~\ref{supp:annotation}), masses are scaled with their inertia, and the body mass is scaled for the 224 freestanding objects only. Band: exact 95\% interval. The 11 replays that the simulator did not finish are left out.}
\label{fig:supp_perturb}
\end{figure*}

\noindent\textbf{Sensitivity to physical parameters.}
Each episode is verified under one set of physical parameters, some of them inferred (Sec.~\ref{supp:annotation}).
To measure how much the episodes depend on these values, we replay the 500 random episodes of Sec.~\ref{supp:quality} with one parameter of the object or the hand scaled by a factor from $\frac{1}{4}$ to 4 (Fig.~\ref{fig:supp_perturb}).
A replay runs the episode's motion program again in simulation, without the agent, and the program's run-time re-planning and extended grasp-following (Sec.~\ref{supp:programs}) still react to the physics, changing the commands in nearly half of the perturbed replays.
Most replays still succeed: at least 78\% when a parameter is halved or doubled, and at least 67\% when it is scaled by 4 or $\frac{1}{4}$.
Success is most sensitive to friction, at the fingers and in the joint, and otherwise to changes that make the task harder, such as a heavier part or a lower force cap of the fingers.
The motion programs that the agent writes are thus not tuned to the one set of parameters they were verified with, and most of them also work under other physical properties.

\subsection{Quality}
\label{supp:quality}

\begin{figure}[ht]
\centering
\includegraphics[width=\columnwidth]{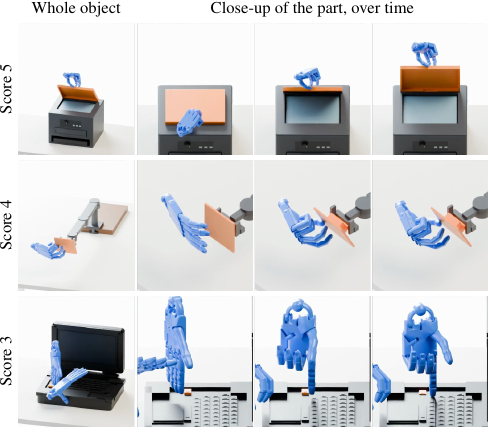}
\caption{\textbf{Rated episodes of \dataset at scores 5, 4, and 3}, in frames of the videos the rater watches. 5: ``Open the scanner lid on the all-in-one printer fully.'' 4, tagged for contact: ``Lower the VESA plate on the monitor arm fully.'' 3, tagged for contact, hand motion, and the outcome: ``Press the left function key on the laptop all the way down,'' with two hands.}
\label{fig:supp_quality}
\end{figure}

Every episode of \dataset met its task's success rule in simulation, but the rule does not check whether the instruction fits the object, whether the part's physical behavior is plausible, or whether a person would move the part this way.
To estimate how many episodes fall short in these respects, we rate 500 episodes drawn uniformly at random from \dataset.
The rater watches each episode with its instruction, scores it from 1 to 5 with the rubric of Tab.~\ref{tab:supp_quality}, and tags the causes of any score below 5.
Of the 500 episodes, 455 (91.0\%) are rated 5, and the mean score is 4.86.
No episode is rated 1 or 2, \ie, wrong or questionable.
Of the 45 episodes rated 3 or 4, most are tagged for contact (39), followed by hand motion (9) and the outcome (7); none is tagged for the instruction or the physical properties.
Fig.~\ref{fig:supp_quality} shows an episode at each of the scores 5, 4, and 3.

\begin{table}[ht]
\centering
\small
\setlength{\tabcolsep}{3pt}
\tabzebra
\begin{tabular}{@{}cP{0.71\columnwidth}r@{}}
\toprule
Score & Definition & Episodes \\
\midrule
5 & The instruction fits the object and part, and the part reaches the goal as a person would move it, without visible artifacts. & 455 \\
4 & As 5, but with minor artifacts (\eg, slight finger penetration, jitter, or a small motion of the body) that do not change the interaction. & 18 \\
3 & The task is done, but the interaction is unnatural, \eg, an odd hand pose or wrist path, a dragged or tipped body, or contact with the palm or knuckles where a person would use the fingertips. & 27 \\
2 & Questionable: the instruction is ambiguous or partly wrong, the physical behavior is implausible (\eg, a heavy part moving too easily), or the goal is barely reached. & 0 \\
1 & Wrong: the instruction does not match the episode, or the part moves through a simulation artifact. & 0 \\
\bottomrule
\end{tabular}
\caption{\textbf{Quality rubric for \dataset}, with the number of the 500 rated episodes per score. Tags for scores below 5: instruction, physical properties, contact, hand motion, and outcome.}
\label{tab:supp_quality}
\end{table}

\subsection{Diverse Episodes of One Task}
\label{supp:diverse}

\begin{figure*}[ht]
\centering
\includegraphics[width=\textwidth]{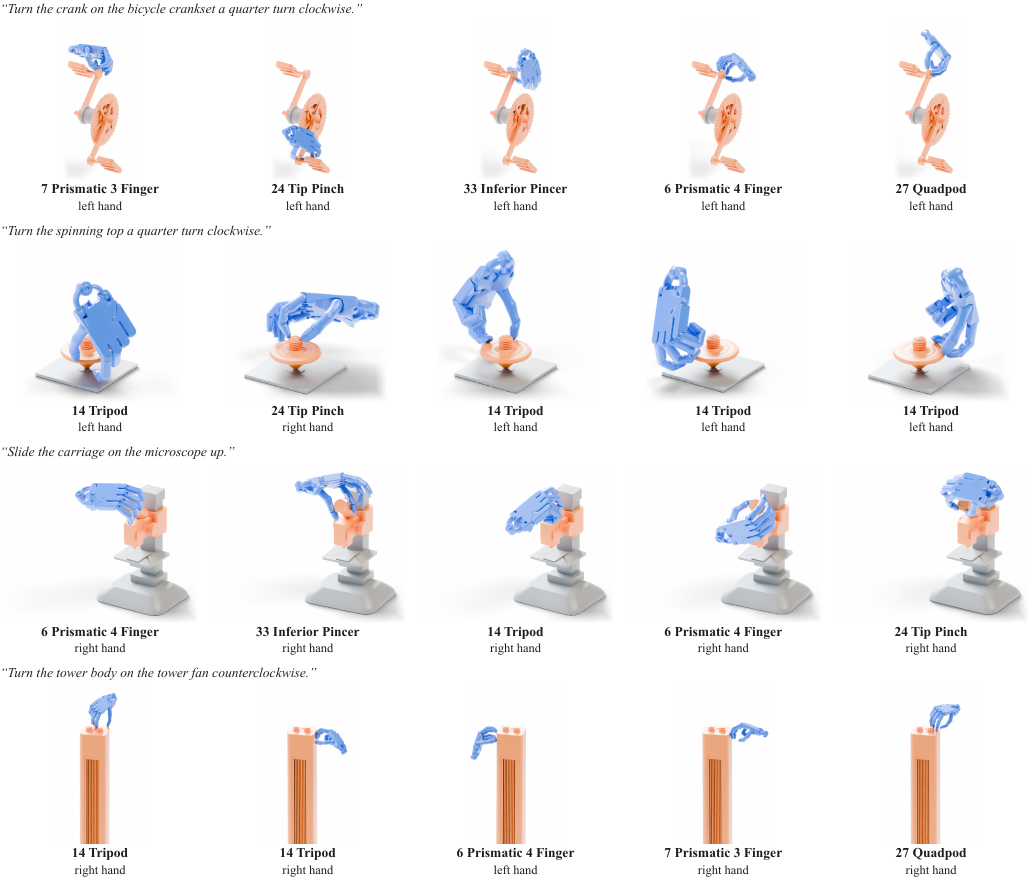}
\caption{\textbf{Diverse episodes of one task.} Each row is one \bench task, and its five tiles are five successful runs at mid-motion, with the hand template and hand under each tile. The first tile is the standard run, and each later run is asked for a contact candidate or hand template different from those of the earlier successes. Runs that share a template approach the part from different sides, \eg, the four tripod grasps of the spinning top approach it from the right, the left, the front, and the back. Hands are blue and the moving part is orange.}
\label{fig:supp_diverse}
\end{figure*}

\dataset keeps one episode per task, but \method can produce several distinct episodes of the same task.
We draw 20 tasks at random from those that \method solves on \bench, and run it five times on each.
The first run uses the standard configuration.
In each later run, the initial history also lists the hand poses of the earlier successful episodes (their contact candidates, hand templates, and hands) and asks the agent to use a different contact candidate or hand template.
On average, 4.75 of the 5 runs of a task succeed, and they use 4.45 distinct combinations of contact candidate, hand template, and hand (Fig.~\ref{fig:supp_diverse}).

\section{\bench Details}
\label{supp:bench}
\appendixref{Sections~4.2 and~4.3}{\Cref{sec:benchmark,sec:benchmark_results}} of the main paper evaluate \method, baselines, and ablations on \bench.
We detail the protocol, the baselines, and the ablations (Sec.~\ref{supp:protocol}), and count the simulated runs of each method, with controls for verification and for the agent (Sec.~\ref{supp:budget}).
We then measure how the results of \method vary between runs (Sec.~\ref{supp:variance}), replace the agent's LLM (Sec.~\ref{supp:llms}), analyze the agent's tool use (Sec.~\ref{supp:tooluse}) and the failures of \method (Sec.~\ref{supp:failures}), and evaluate \method on a harder task set (Sec.~\ref{supp:hard}).

\subsection{Protocol, Baselines, and Ablations}
\label{supp:protocol}

\noindent\textbf{Protocol.}
Every method runs once per benchmark task.
By ending condition, 90 tasks are scored after release, 7 during a sustained hold, and 3 at peak actuation.
\method and the ablations that run the agent themselves, (a3)--(a6), use the budgets in \appendixref{Sec.~4.1}{\cref{sec:implementation}} of the main paper.
As when generating \dataset, \method verifies its programs in simulation with the success rule that scores the benchmark (\appendixref{Sec.~3.2.3}{\cref{sec:feedback}} of the main paper), so its SR is the share of tasks for which it finds a verified episode within its budgets.
The methods without simulation feedback in \appendixref{Tab.~2}{\cref{tab:ablation}} of the main paper run without this check, and so does (a7), which simulates \method's hand poses once.

\noindent\textbf{Baselines.}
(b1) LLM keypoints + IK tests the LLM without our harness: the same LLM, given the object and the instruction, specifies the interaction from the approach to the withdrawal as sparse wrist and fingertip keypoints.
The LLM corrects invalid keypoints from a geometric validator's feedback, up to six times, without simulation.
PyRoki~\cite{kim2025pyroki} converts the keypoints into hand trajectories, which run in our simulation, and a task without a valid plan counts as a failure.
(b2) GraspQP + ArtiGrasp runs ArtiGrasp's released policy with MANO hands in its own simulator, RaiSim~\cite{hwangbo2018per}, with one deterministic episode per task.
Each object is reduced to ArtiGrasp's two-body form, \ie, the moving part and one rigid body for the rest of the object, and keeps our collision shapes, masses, and joint damping.
It is placed as in our scene, with the base of a mounted object fixed.
RaiSim's default friction coefficient of 3.0 applies to the hand's contacts.
The reference grasp of the right hand is the best of 32 GraspQP~\cite{zurbrugg2025graspqp} initializations, and the left hand is kept away from the object.
An episode has 3\,s of manipulation, a 0.5\,s withdrawal, and 0.5\,s at rest, and we score it with our success rule and progress.
With our changes disabled, our environment is identical to ArtiGrasp's released ARCTIC evaluation, in which the policy succeeds on 45.4\% of the 560 episodes (ArtiGrasp~\cite{zhang2024artigrasp} reports 55\%).
On \bench, it succeeds on 4 of the 78 non-prismatic tasks, which suggests a domain gap (\appendixref{Sec.~4.3}{\cref{sec:benchmark_results}} of the main paper).
(b3) GraspQP + joint-axis motion runs GraspQP from 2,048 initializations with our hand, checks the 256 grasps that GraspQP scores best (lowest energy) for validity, \ie, fingertips on the target part and no collision, and simulates the first valid grasp whose joint-axis motion compiles in our setup.
The 34 tasks without such a grasp count as failures of (b3).

\noindent\textbf{Ablations.}
The ablations follow \appendixref{Sec.~4.3}{\cref{sec:benchmark_results}} of the main paper.
(a1) runs no agent: it executes the grasp found by template search with joint-axis motion.
(a3)--(a6) run the agent with the corresponding restricted harness and the same budgets as \method.
(a3) skips hand pose screening and simulation feedback, so its final program is simulated once for evaluation.
(a2) simulates the hand poses chosen in (a3) with joint-axis motion.
(a7) measures how far joint-axis motion goes once suitable contacts are found (\appendixref{Sec.~4.3}{\cref{sec:benchmark_results}} of the main paper): on each task, it keeps the hand pose of \method's final program, found with simulation feedback, and simulates it once with a 2\,s joint-axis motion.

\subsection{Simulation Budget}
\label{supp:budget}
\method verifies its programs in simulation, whereas the methods without simulation feedback simulate at most one program per task.
Tab.~\ref{tab:supp_budget} counts the simulated runs per task of each method in \appendixref{Tab.~2}{\cref{tab:ablation}} of the main paper: screening runs (Sec.~\ref{supp:placement}), programs simulated in program tests, and full-episode simulations.
\method simulates 59.5 runs per task on average, 92\% of them screening runs.

To measure how much verification alone closes the gap to \method, we give (b3) the same check.
A \emph{verified best-of-$k$} search simulates (b3)'s valid grasps, in (b3)'s order and up to 32 per task, each with (b3)'s joint-axis motion, and solves a task if any of the first $k$ grasps meets the success rule.
We fixed this design before the first run, and $k=1$ reproduces (b3) on every task.
The SR rises from 22\% to 46\% at $k=8$ and to 47\% at $k=32$, which simulates 7.4 runs per task on average (Tab.~\ref{tab:supp_bestofk}).
A larger $k$ would add little: 46 of the 47 successes come within $k=8$, (b3) has no grasp to simulate on 34 tasks, and on 19 others none of its grasps succeeds.
\method solves 41 tasks that best-of-32 does not, and best-of-32 solves 5 that \method does not.
Verification thus doubles the SR of (b3), which nonetheless stays 36 points below that of \method.

To measure what the agent adds to the harness, we also run the harness without the agent.
An agent-free search places every contact candidate with each of its suggested templates, with either hand and in two orientations, by a deterministic placement without LLM calls, screens these poses as \method does, and executes the best screening program once.
Without a limit on the number of poses, it simulates 70.6 runs per task, more than \method, and solves 70 tasks (Tab.~\ref{tab:supp_budget}).
\method solves 13 tasks that the agent-free search does not, and the search solves none that \method does not. On 12 of these 13 tasks, \method uses what the search lacks: a program that the agent wrote (7), a supporting hand (5), or a point that the agent chose on the part instead of a contact candidate (4; counts overlap).
From (b3) to its verified best-of-32, the agent-free search, and \method, the SR rises from 22\% to 47\%, 70\%, and 83\%: \method solves the most tasks, with fewer simulated runs than the agent-free search, and each step adds tasks.

\begin{table}[t]
\centering
\footnotesize
\setlength{\tabcolsep}{2.6pt}
\tabzebra
\begin{tabular}{@{}lrrrrr@{}}
\toprule
& & \multicolumn{4}{c}{Simulated runs per task} \\
\cmidrule(l){3-6}
Method & SR & Screen. & Tests & Full & Total \\
\midrule
(b1) LLM keypoints + IK & 5 & -- & -- & 0.95 & 0.95 (1) \\
(b2) GraspQP + ArtiGrasp & 4 & -- & -- & 0.78 & 0.78 (1) \\
(b3) GraspQP + joint-axis motion & 22 & -- & -- & 0.66 & 0.66 (1) \\
(a1) Template search & 17 & -- & -- & 0.74 & 0.74 (1) \\
(a2) Agent \& template & 27 & -- & -- & 0.88 & 0.88 (1) \\
(a3) w/o simulation & 27 & -- & -- & 0.88 & 0.88 (1) \\
(a4) w/o template (keypoints) & 42 & 4.72 & 6.25 & 0.82 & 11.8 (9) \\
(a5) w/o template (GraspQP) & 57 & 5.90 & 3.14 & 0.85 & 9.9 (9) \\
(a6) Two templates & 72 & 16.6 & 5.13 & 1.07 & 22.8 (20.5) \\
(a7) w/o motion planning & 71 & -- & -- & 0.98 & 0.98 (1) \\
Agent-free search & 70 & 69.7 & -- & 0.94 & 70.6 (55.5) \\
\midrule
\textbf{\method} & 83 & 54.5 & 3.96 & 1.06 & 59.5 (54.5) \\
\bottomrule
\end{tabular}
\caption{\textbf{Simulated runs per task on \bench} for each method in \appendixref{Tab.~2}{\cref{tab:ablation}} of the main paper and the agent-free search, as means over the 100 tasks, with the median of the total in parentheses. \emph{Screen.}: screening runs (Sec.~\ref{supp:placement}); \emph{Tests}: programs simulated from the final approach to the part; \emph{Full}: whole episodes simulated from the hand's initial pose (Sec.~\ref{supp:feedback}); \emph{Total}: their sum. Methods without simulation feedback simulate at most one program, none when they produce no valid one or, for (b2), on prismatic tasks. (a2) and (a7) re-simulate hand poses found by (a3) and \method, respectively. Unlike Tab.~\ref{tab:supp_tools}, the counts include simulations that the harness runs without an agent call, \eg, re-tests of failed programs on failed tasks and the final simulation of a submitted program. (a6) skips some fixed-base screening runs; under the same rule, \method would total 48.2 runs.
}
\label{tab:supp_budget}
\end{table}

\begin{table}[t]
\centering
\small
\setlength{\tabcolsep}{4pt}
\tabzebra
\begin{tabular}{@{}lrrrrrr@{}}
\toprule
$k$ & 1 & 2 & 4 & 8 & 16 & 32 \\
\midrule
SR & 22 & 31 & 42 & 46 & 46 & 47 \\
Prog. & 31.5 & 39.8 & 46.9 & 50.1 & 50.1 & 51.1 \\
Runs & 0.66 & 1.24 & 2.20 & 3.81 & 5.88 & 7.44 \\
\bottomrule
\end{tabular}
\caption{\textbf{Verified best-of-$k$ for (b3)} on \bench. SR / Prog.\ (\%) as in \appendixref{Tab.~2}{\cref{tab:ablation}} of the main paper; Runs: mean simulated runs per task; $k=1$ is (b3), and \method reaches 83 / 87.5.}
\label{tab:supp_bestofk}
\end{table}

\subsection{Repeated Runs}
\label{supp:variance}
\appendixref{Table~2}{\Cref{tab:ablation}} of the main paper reports one run of each method.
To measure how much the result of \method varies between runs, we run it four more times on \bench with the same configuration, \ie, the same LLM, prompts, budgets, and success rule.
Over the five runs (Tab.~\ref{tab:supp_variance}), \method reaches an SR of 82.4 $\pm$ 1.8\% (80--84\%) and a progress of 85.0 $\pm$ 1.6\%, mean $\pm$ standard deviation.
Most tasks have the same outcome in every run: 76 are solved in all five runs and 11 in none, so 13 tasks are solved in some runs but not in others.
Any two runs differ on 3 to 9 tasks.
The 11 tasks that no run solves are among the 17 failures of Sec.~\ref{supp:failures}, so most of these failures recur in every run.
\begin{table}[ht]
\centering
\small
\setlength{\tabcolsep}{4pt}
\tabzebra
\begin{tabular}{@{}lccc@{}}
\toprule
Run & SR & Prog. & Turns \\
\midrule
1 (\appendixref{Tab.~2}{\cref{tab:ablation}} of the main paper) & 83 & 87.5 & 5 \\
2 & 80 & 83.8 & 4 \\
3 & 84 & 85.2 & 5 \\
4 & 81 & 83.3 & 5 \\
5 & 84 & 85.0 & 5 \\
\midrule
\textbf{Mean $\pm$ std} & 82.4 $\pm$ 1.8 & 85.0 $\pm$ 1.6 & 4.8 $\pm$ 0.4 \\
\bottomrule
\end{tabular}
\caption{\textbf{Five runs of \method on \bench}, with the same configuration. SR / Prog.\ (\%) as in \appendixref{Tab.~2}{\cref{tab:ablation}} of the main paper and the median number of turns, per run and as the mean $\pm$ standard deviation over the runs.}
\label{tab:supp_variance}
\end{table}

\subsection{Other Agent LLMs}
\label{supp:llms}

The harness is not specific to Gemini-3.8-Flash~\cite{google2026gemini38flash}, which all other experiments use.
In Tab.~\ref{tab:supp_llms}, we replace the agent's LLM, Gemini-3.8-Flash, with Claude-Sonnet-5.5~\cite{anthropic2026sonnet55}, Claude-Fable-5.2~\cite{anthropic2026fable52}, Claude-Opus-5.5~\cite{anthropic2026opus55}, Gemini-4-Argon~\cite{google2026gemini4argon}, or Gemini-4-Hydrogen~\cite{google2026gemini4hydrogen}, all with medium reasoning effort, with the same harness, prompts, and budgets.
Gemini-4-Hydrogen brings the spatial and embodied reasoning of Gemini Robotics ER~2 to a fast model~\cite{gruenstein2026hydrogen}.
Costs are counted at Gemini-3.8-Flash's prices, so all six models have the same token budget.
At list prices, a task costs 0.4 times as much with Claude-Sonnet-5.5, 1.3 times as much with Claude-Opus-5.5 or Gemini-4-Hydrogen, 1.9 times as much with Gemini-4-Argon, and 2.3 times as much with Claude-Fable-5.2.
Claude-Fable-5.2 solves 84 tasks, Claude-Opus-5.5 and Gemini-4-Argon 85, and Gemini-4-Hydrogen 86, one to three more than Gemini-3.8-Flash.
These differences are no larger than those between the five runs of Gemini-3.8-Flash, which solve 80 to 84 tasks (Sec.~\ref{supp:variance}), so one run per model does not rank these models.
Claude-Sonnet-5.5 solves 74, fewer than any run of Gemini-3.8-Flash.
All five models take a median of 4 turns, one fewer than Gemini-3.8-Flash.

\noindent\textbf{Reasoning effort.}
We also run Gemini-3.8-Flash with low and high reasoning effort instead of medium (Tab.~\ref{tab:supp_llms}, bottom).
Both solve fewer tasks, 77 and 76, than any of the five runs with medium effort, which solve 80 to 84.
Low effort uses no reasoning tokens in placement calls and costs a third as much per task.
High effort uses about twice as many reasoning tokens per placement call without placing better hand poses, so 24 of its tasks reach the cost limit, 20 of them unsolved, against 7 to 12 tasks in each run with medium effort.
Medium effort, our default, thus solves the most tasks at a moderate cost.

\begin{table}[ht]
\centering
\small
\setlength{\tabcolsep}{3.5pt}
\tabzebra
\begin{tabular}{@{}lrrrr@{}}
\toprule
Agent LLM & SR & Prog. & Turns & Cost (\$) \\
\midrule
Claude-Sonnet-5.5 & 74 & 77.8 & 4 & 0.25 \\
Claude-Fable-5.2 & 84 & 84.9 & 4 & 1.52 \\
Claude-Opus-5.5 & 85 & 85.5 & 4 & 0.82 \\
Gemini-4-Argon & 85 & 85.7 & 4 & 1.24 \\
Gemini-4-Hydrogen & 86 & 88.5 & 4 & 0.87 \\
\midrule
\textbf{Gemini-3.8-Flash} (default) & 83 & 87.5 & 5 & 0.65 \\
\midrule
Gemini-3.8-Flash, low effort & 77 & 79.3 & 5 & 0.22 \\
Gemini-3.8-Flash, high effort & 76 & 79.3 & 6 & 1.12 \\
\bottomrule
\end{tabular}
\caption{\textbf{Agent LLMs on \bench.} SR / Prog.\ (\%) as in \appendixref{Tab.~2}{\cref{tab:ablation}} of the main paper, the median number of turns, and the mean API cost per task at list prices. Over five runs, Gemini-3.8-Flash reaches an SR of 82.4 $\pm$ 1.8 (Tab.~\ref{tab:supp_variance}).}
\label{tab:supp_llms}
\end{table}

\subsection{Tool Use}
\label{supp:tooluse}

\begin{figure*}[ht]
\centering
\includegraphics[width=\textwidth]{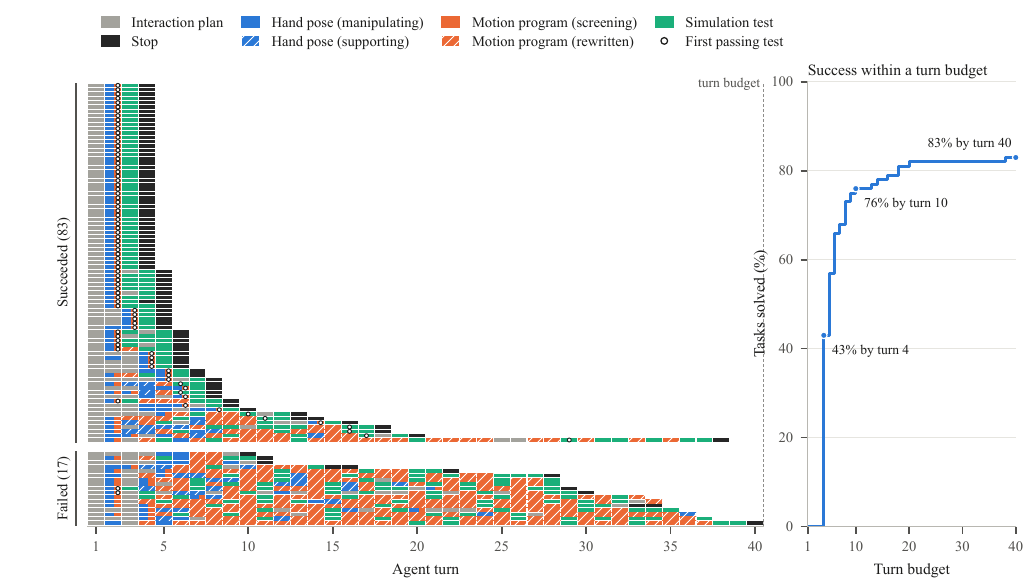}
\caption{\textbf{Tool calls of \method on the 100 tasks of \bench.}
Left: each row is a task and each cell an agent turn, colored by the tool called, with successes above failures and rows sorted by the number of turns.
An orange strip in a hand pose cell marks the ready-to-use screening programs returned by that call, and hatched orange cells are motion programs that the agent rewrites itself.
Interaction plan cells include the agent's kinematic queries of the part's motion and its notes.
A dot marks the first test that meets the success rule.
Right: share of tasks solved within a given number of turns.}
\label{fig:supp_timeline}
\end{figure*}

Fig.~\ref{fig:supp_timeline} shows the agent's tool calls on all 100 tasks, and Tab.~\ref{tab:supp_tools} summarizes them per task.
Most successes are short: 76 tasks are solved within 10 turns.
Joint-axis motion often suffices: with the hand poses of \method's final programs, it solves 71\% of the tasks (a7, \appendixref{Tab.~2}{\cref{tab:ablation}} of the main paper).
The agent writes its own motion programs mainly on the harder tasks, including all 15 failed tasks with a placed hand pose.
Of the 83 successes, 73 submit a screening program and 10 the agent's own program.
Of the 13 tasks that \method solves and (a7) does not, 7 submit the agent's own program and 6 a screening program, whose joint-axis motion lasts 3\,s instead of (a7)'s 2\,s; (a7) solves one task that \method does not.
\begin{table}[ht]
\centering
\small
\setlength{\tabcolsep}{2.4pt}
\tabzebra
\begin{tabular}{@{}lccc@{}}
\toprule
Per task (mean\,/\,median) & Solved (83) & Failed (17) & All (100) \\
\midrule
Agent turns & \mm{6.2}{4.0} & \mm{27.2}{29.0} & \mm{9.8}{5.0} \\
Hand poses, manipulating & \mm{4.8}{4.0} & \mm{8.0}{8.0} & \mm{5.3}{4.0} \\
Hand poses, supporting & \mm{0.2}{0.0} & \mm{1.6}{2.0} & \mm{0.4}{0.0} \\
Screening programs & \mm{13.3}{10.0} & \mm{9.8}{6.0} & \mm{12.7}{10.0} \\
Motion programs (rewritten) & \mm{0.7}{0.0} & \mm{13.6}{14.0} & \mm{2.9}{0.0} \\
Simulation tests & \mm{1.8}{1.0} & \mm{8.4}{9.0} & \mm{3.0}{1.0} \\
Harness-screened poses & \mm{45}{34} & \mm{88}{86} & \mm{53}{41} \\
API cost (\$) & \mm{0.45}{0.36} & \mm{1.63}{1.93} & \mm{0.65}{0.38} \\
\bottomrule
\end{tabular}

\caption{\textbf{Tool use of \method per task on \bench.} Simulation tests count the programs simulated in the agent's program tests and full-episode simulations; one program test can simulate several. Harness-screened poses are extra hand poses that the harness places and screens, without LLM calls, at the agent's chosen contact candidates (Sec.~\ref{supp:placement}).}
\label{tab:supp_tools}
\end{table}

\subsection{Failure Cases}
\label{supp:failures}

\begin{figure*}[ht]
\centering
\includegraphics[width=0.95\textwidth]{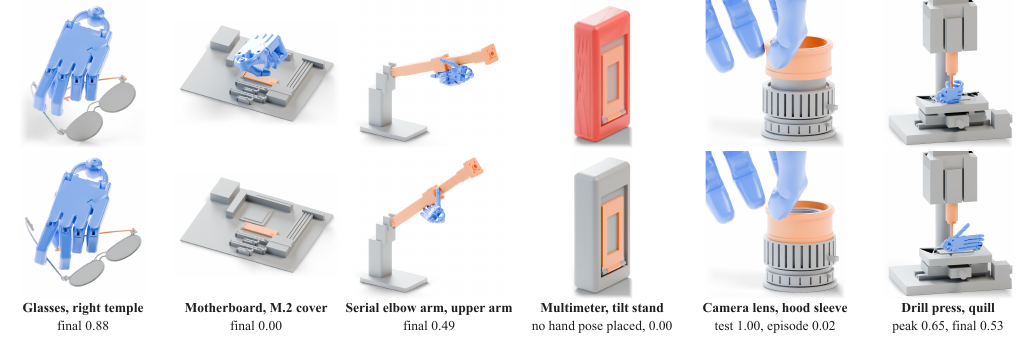}
\caption{\textbf{Failure cases of \method}, six of its 17 failures on \bench, with the target part in orange. Top: the moment of failure; bottom: the end of the episode.
(1)~Swinging the temple, the hand tips the light glasses onto a lens, and they end up hanging from the fingers.
(2)~The fingers close over the thin M.2 cover and slide off it, so the cover never moves.
(3)~The fingertip push under the 3.2\,kg arm, which needs about 26\,N\,m, stalls at 0.26 and the withdrawing hand then pushes it to 0.49.
(4)~No hand pose is placed: the approach check takes each concave mesh as its convex hull (Sec.~\ref{supp:placement}), and the bumper's hull (red, translucent) encloses the recessed stand.
(5)~A program that extends the sleeve fully in its test (1.00) reaches 0.54 in the full episode, and the sleeve then slides back to 0.02.
The evaluated program is a different one and reaches 0.78.
(6)~Only one of the four contact regions lands on the quill's 17.5\,mm edge strip, and the hand is blocked by the table below; the quill peaks at 0.65, below the threshold of 0.90, and ends at 0.53.}
\label{fig:supp_failures}
\end{figure*}

\noindent\textbf{Failures on \bench.}
\method fails on 17 tasks of \bench.
Tab.~\ref{tab:supp_failure_causes} counts them by cause, and Fig.~\ref{fig:supp_failures} shows six of them.
Five failures involve \emph{small, light objects} that the hand carries or tips.
In screening, each of the five reaches its goal with the base fixed but never with the base free, so base motion, not the contact on the part, causes these failures.
The agent requests 12 supporting-hand poses on these tasks to hold the base, but none is accepted.
Three involve \emph{thin parts}: edge strips of 12.5 to 27.5\,mm that the fingers close over or slide off.
Four involve a \emph{high required force}: the part is heavy or the contact candidates lie close to its axis, so every candidate needs at least 40\,N, the ``whole hand'' level of the description (Sec.~\ref{supp:annotation}).
Two have a \emph{blocked approach}: every approach to the part is rejected, so no hand pose is placed.
On the multimeter, the approach check takes the bumper's concave mesh as its convex hull (Sec.~\ref{supp:placement}), which encloses the stand.
In two other tasks, programs meet the success rule in a program test but fall \emph{short in the full episode}.
On the light bulb, the contact regions land, but the \emph{part does not move}.

\noindent\textbf{Failures in \dataset.}
To estimate how often these causes occur at scale, we express them as rules on each task's records, with thresholds set from the 17 failures of \bench.
We apply the rules to the 5,141 tasks attempted for \dataset without an episode (Tab.~\ref{tab:supp_failure_causes}).
The labels come from the records without new simulations, so they indicate the likely cause.
The same causes occur, in different proportions.
Thin parts (23\%) and blocked approaches (22\%) are the most common causes, followed by high required force (15\%).
Small, light objects account for only 2\%, since few tasks involve them: 661 of the 28,457 tasks concern freestanding objects under 0.2\,kg.
Another 31\% fit none of these causes.
\begin{table}[ht]
\centering
\small
\setlength{\tabcolsep}{4pt}
\tabzebra
\begin{tabular}{@{}lccc@{}}
\toprule
Cause & \bench & \multicolumn{2}{c}{\dataset} \\
\midrule
Small, light object & 5 & 112 & (2.2\%) \\
Thin part & 3 & 1,189 & (23.1\%) \\
High required force & 4 & 791 & (15.4\%) \\
Blocked approach & 2 & 1,137 & (22.1\%) \\
Short in the full episode & 2 & 166 & (3.2\%) \\
Part does not move & 1 & 90 & (1.8\%) \\
Undone by the hand & 0 & 40 & (0.8\%) \\
Other & 0 & 1,616 & (31.4\%) \\
\midrule
\textbf{Total} & \textbf{17} & \textbf{5,141} & \\
\bottomrule
\end{tabular}
\caption{\textbf{Failure causes} on \bench and among the tasks attempted for \dataset without an episode. Rules, applied in this order: \emph{blocked approach} if the approach check refuses every placement; \emph{short in the full episode} if a program test meets the success rule but the full episode does not; \emph{undone by the hand} if the part reaches 90\% of its goal and ends below it; \emph{high required force} if every contact candidate needs at least 40\,N; \emph{small, light object} if a freestanding object under 0.2\,kg meets the rule in screening only with its base fixed; \emph{thin part} if the contact regions do not hold an edge strip under 30\,mm; \emph{part does not move} if the contact regions land but the part moves by less than 1\%.}
\label{tab:supp_failure_causes}
\end{table}

\subsection{\bench-Hard}
\label{supp:hard}

To evaluate \method on harder tasks, we select 100 additional tasks with an LLM judge.
The judge is the agent's LLM, Gemini-3.8-Flash with medium reasoning effort, and receives a task's initial history $H_0$, \ie, what the agent sees before its first turn.
It rates how hard the task is for the agent from 1 (easy) to 5 (hard) and gives the probability $p_\text{fail}$ that the agent fails.
As examples, its prompt holds the initial histories and turns of five successes and five failures of \method on \bench (Listing~\ref{lst:judge}).
We query it three times per task and average the answers.

The candidate tasks are the single-step tasks on the 1,022 objects of \dataset held out for testing, excluding \bench's own tasks: the 2,961 tasks that data generation solved and the 373 that it attempted but never solved.
A never-solved task may be impossible rather than hard, so it is kept only if its part needs at most 65\,N at the fingertip, its middle and largest extents are at least the 1st percentiles of solved parts (11.7 and 21.0\,mm), and it is judged doable by a human hand.
We rank each set by mean $p_\text{fail}$, with at most two tasks per object, and keep the top 75 never-solved and the top 25 solved tasks.
The 100 tasks cover 85 objects from 56 categories, all rated 5 by the judge.

\begin{figure}[ht]
\centering
\includegraphics[width=\columnwidth]{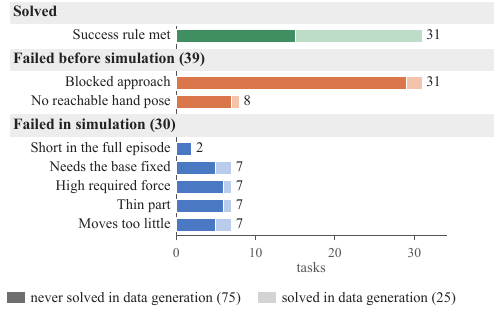}
\caption{\textbf{Outcomes of \method on the 100 tasks of \bench-Hard}, for the 75 tasks that data generation never solved (dark) and the 25 it solved (light). A failed task gets the first rule that applies: \emph{blocked approach} if placement refuses every requested hand pose; \emph{no reachable hand pose} if no motion program can reach the placed poses, move the part from them, and withdraw; \emph{short in the full episode} if a program test meets the success rule but the full episode does not; \emph{needs the base fixed} if only screening runs with the base fixed meet the rule; \emph{high required force} if the part needs more than a light effort against gravity; \emph{thin part} if the part is thinner than 10\,mm; \emph{moves too little} if the part stays short of the goal in every test. Unlike in Tab.~\ref{tab:supp_failure_causes}, force and thickness are judged on the part, not on its contact candidates, and the base rule applies whatever the object's mass.}
\label{fig:supp_hard_outcome}
\end{figure}

We run \method once per task with the same model, success rule, and budgets as on \bench.
Tab.~\ref{tab:supp_hard} compares the results on both sets.
The success rate of \method drops from 83\% to 31\%, and that of (b3) from 22\% to 14\%.
\method solves 15 of the 75 tasks that data generation never solved.
Its median number of turns per task rises from 5 on \bench to 11. Of its 69 failures, 39 happen before any simulation (Fig.~\ref{fig:supp_hard_outcome}).
Of these, 31 have a \emph{blocked approach}: hand pose placement refuses every pose that the agent requests, so no pose is placed.
The other 8 have \emph{no reachable hand pose}: poses are placed, but no motion program can reach them, move the part from them, and withdraw, so nothing is simulated.

\begin{table}[ht]
\centering
\small
\setlength{\tabcolsep}{3pt}
\tabzebra[3]
\begin{tabular}{@{}lcccc@{}}
\toprule
& \multicolumn{2}{c}{\bench} & \multicolumn{2}{c}{\bench-Hard} \\
\cmidrule(lr){2-3}\cmidrule(l){4-5}
Method & SR\,/\,Prog. & Turns & SR\,/\,Prog. & Turns \\
\midrule
(b3) & \mm{22}{31.5} & -- & \mm{14}{17.5} & -- \\
\midrule
\textbf{\method} & \mm{\textbf{83}}{\textbf{87.5}} & 5 & \mm{\textbf{31}}{\textbf{37.3}} & 11 \\
\bottomrule
\end{tabular}
\caption{\textbf{Results on \bench and \bench-Hard.} SR / Prog.\ (\%) as in \appendixref{Tab.~2}{\cref{tab:ablation}} of the main paper, and the median number of agent turns, with one run per task.}
\label{tab:supp_hard}
\end{table}

\section{Additional Details for Applications}
\label{supp:motiongen}

In \appendixref{Sec.~4.4}{\cref{sec:motion_synthesis_application}} of the main paper, we pretrain two hand-object motion generation models, BimArt~\cite{zhang2025bimart} and Text2HOI~\cite{cha2024text2hoi}, on \dataset and finetune them on ARCTIC.
Sec.~\ref{supp:retarget} describes the retargeting from the Shadow hand to MANO, Sec.~\ref{supp:bimart} the training of BimArt, and Sec.~\ref{supp:text2hoi} that of Text2HOI, with our reimplementation of its evaluation metrics.
Tab.~\ref{tab:supp_hparams} lists their training settings.

\begin{table}[ht]
\centering
\footnotesize
\setlength{\tabcolsep}{3pt}
\tabzebra
\begin{tabular}{@{}lP{0.37\columnwidth}P{0.37\columnwidth}@{}}
\toprule
 & Pretraining & Finetuning on ARCTIC \\
\midrule
\tabgroup{3}{\emph{BimArt (motion model)}}
Optimizer & AdamW, weight decay $10^{-6}$ & same \\
Learning rate & $10^{-4}$, 100-step linear warm-up & same \\
Schedule & cosine to 0 at 535K steps & cosine to 0 at epoch 200 \\
Weights used & EMA, final & EMA, epoch 200 \\
Batch size & 100 & 100 \\
Dropout & 0.3 & 0.1 \\
GPUs and time & 1 H100, 15.3\,h & 1 H100, 7.2\,h \\
\tabgroup{3}{\emph{Text2HOI}}
Optimizer & AdamW, weight decay $10^{-2}$ & same \\
Learning rate & contact $10^{-3}$, no warm-up; motion $10^{-4}$, 3K-step linear warm-up & contact $10^{-3}$, motion $10^{-4}$, refiner $10^{-4}$, no warm-up \\
Schedule & contact constant; motion cosine to 0 at 150K steps & constant \\
Weights used & final & final \\
Batch size & 64 & 64 \\
Dropout & 0.1 & 0.1 \\
GPUs and time & 1 H100, 12.4\,h & 1 H100, 8.1\,h \\
\bottomrule
\end{tabular}
\caption{\textbf{Training settings of the models in \appendixref{Tab.~3}{\cref{tab:main}} of the main paper.} Finetuning follows each model's released code and is the same for both initializations; a pretrained model starts finetuning from its pretrained weights with a fresh optimizer and schedule. Times are wall-clock, including data loading.}
\label{tab:supp_hparams}
\end{table}

\subsection{Retargeting to MANO}
\label{supp:retarget}

We retarget each episode from the Shadow hand to the MANO hand~\cite{romero2017embodied} by fitting MANO to the Shadow hand's motion.
In every frame, 21 points of the Shadow hand are matched to MANO: the palm origin to the MANO wrist, the origins of the knuckle, middle, and distal links of each finger to the three MANO joints of that finger, and the five fingertips to the MANO fingertip vertices.
The MANO hand shape is fitted once to the bone lengths of the Shadow hand and is the same for all episodes.
Each episode is initialized by rigidly aligning the MANO wrist and four knuckles with those of the Shadow hand, and all its frames are then optimized together with 600 Adam steps.
The loss is the distance between matched points, with fingertips weighted by~2 and thumb joints by~1.5, plus a prior toward the rest pose and penalties on joint velocity and acceleration that keep the motion smooth.
Contact is then corrected in a second step that follows ARCTIC's contact cleaning~\cite{fan2023arctic}: per-frame corrections, smoothed over time (Gaussian, $\sigma=3$ frames), are optimized for 150 Adam steps against the object's exact signed distance.
They allow up to 3\,mm of overlap, make every hand part that the episode records touching the object reach its surface, and keep the hand close to the keypoint fit (at most 18\,mm per joint), with no shift of the whole hand.

\subsection{BimArt}
\label{supp:bimart}

Episodes are cut into 64-frame windows at 30\,Hz, with the object represented, as in BimArt, by its moving part and the rest of the object.
We pretrain the motion model on \dataset with the settings of Tab.~\ref{tab:supp_hparams}, with 592 sequences of held-out objects for validation, and keep the final weights.
We then finetune on ARCTIC's 257 training sequences with BimArt's released code.
Training from random initialization with this code reproduces the denoising error of BimArt's released checkpoint (0.1345 vs.\ 0.1347).
Both initializations share BimArt's released contact model, which is not pretrained.

\subsection{Text2HOI}
\label{supp:text2hoi}

\noindent\textbf{Training.}
We pretrain Text2HOI's contact model (including its object encoder) and its motion model on \dataset: the motion model for 150K steps with a linear warm-up and cosine decay of its learning rate, and the contact model with a constant learning rate (Tab.~\ref{tab:supp_hparams}).
We then finetune both on ARCTIC with Text2HOI's released code, data split, and default settings.
The refiner is trained on ARCTIC only, with a separate refiner for each finetuned motion model.
Generation is given the ground-truth length for both initializations.

\noindent\textbf{Evaluation.}
Text2HOI did not release its action classifier or its realism model, so we train our own action classifier for Acc and measure Realism by penetration.
Realism is the share of frames in which no hand vertex lies more than 1\,cm inside the object.
Our action classifier for Acc follows the protocol of IMoS~\cite{ghosh2022imos}, which Text2HOI also follows.
Its input is the 21 MANO joints of both hands at 15 frames, one from each of 15 equal parts of the motion, relative to the manipulating hand's wrist in the first frame, with zeros for an unused hand.
A two-layer GRU with 256 hidden units is followed by a 256-dimensional ReLU layer and a linear classifier over ARCTIC's 11 actions; the ReLU layer's output serves as the motion feature for FID, Div, and MM.
We train it on the 4,260 real motion segments of the training subjects, with Text2HOI's action labels, using Adam (learning rate $10^{-3}$, batch size 128) for 200 epochs, and keep the final weights.
On the 337 test motions, it reaches a top-3 accuracy of 96.4\% (top-1 87.2\%), the ceiling for Acc.
Text2HOI reports 99.97\% for its own classifier, so our Acc values are comparable across the rows in \appendixref{Tab.~3}{\cref{tab:main}} of the main paper but not with the numbers of Text2HOI's paper.
FID, Div, and MM otherwise follow Text2HOI~\cite{cha2024text2hoi}.

\section{Future Work}
\label{supp:future}
\method needs only a simulation-ready asset and a task instruction, and it verifies each motion program in physics simulation, so it scales with the asset library.
\dataset could thus support robot policy learning: each episode records the PD targets of the hands and every contact force, so it can serve as a demonstration in simulation without the retargeting and tracking that captured motion needs~\cite{liu2025dextrack,li2025maniptrans}, and, with the hands mounted on arms, it could train dexterous policies~\cite{rajeswaran2018learning,jiang2025dexmimicgen} on far more articulated objects than captured datasets cover.
Run on objects generated from real ones~\cite{liu2023paris,zhou2026articraft}, \method could also let a robot practice on the object it will manipulate.

\onecolumn
\section{\dataset Gallery}
\label{supp:gallery}

\begin{figure}[!h]
\centering
\includegraphics[page=1,width=\textwidth,height=0.83\textheight,keepaspectratio]{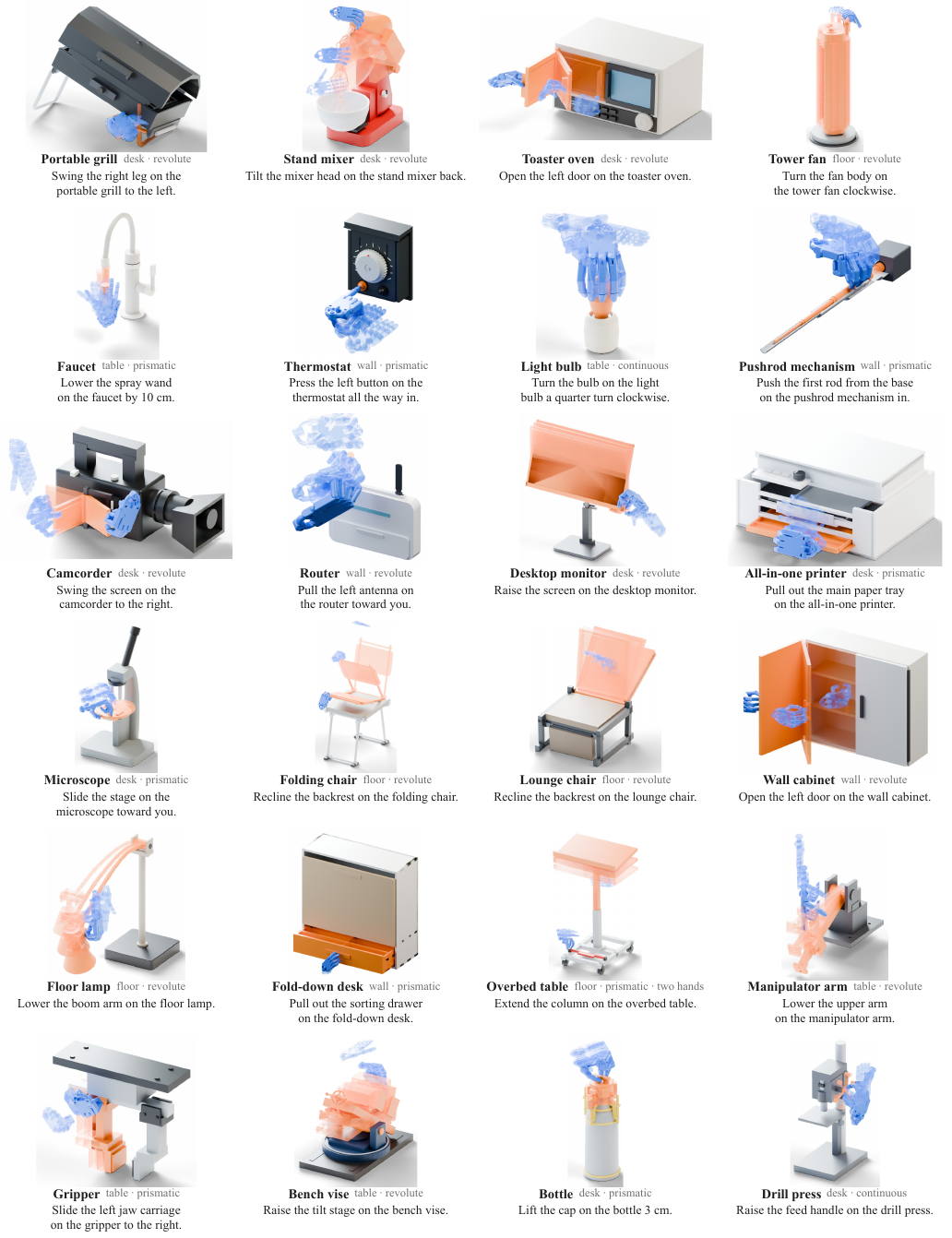}
\caption{\textbf{\dataset gallery.} Each cell shows an episode: the object with its target part in orange and the hands at several moments of the motion, the object's name, its support and joint type, whether the task uses two hands, and the task's instruction.}
\label{fig:supp_gallery1}
\end{figure}

Figs.~\ref{fig:supp_gallery1} and~\ref{fig:supp_gallery2} show 48 episodes of \dataset, each from a different object category, with their task instructions.

\begin{figure}[!t]
\centering
\includegraphics[page=2,width=\textwidth,height=0.93\textheight,keepaspectratio]{supp/fig/supp_gallery.pdf}
\caption{\textbf{\dataset gallery} (continued).}
\label{fig:supp_gallery2}
\end{figure}

\section{Prompts}
\label{supp:prompts}
Listings~\ref{lst:system}-\ref{lst:annotation} give abridged versions of the agent's system prompt and function definitions (Sec.~\ref{supp:history}) and of the asset annotation instructions (Sec.~\ref{supp:annotation}), and Listing~\ref{lst:judge} shows the prompt of the \bench-Hard difficulty judge (Sec.~\ref{supp:hard}).

\newtcbinputlisting[auto counter]{\promptlisting}[3]{%
  listing file={#3}, listing only, enhanced, breakable,
  title={Listing~\thetcbcounter: #1}, label={#2},
  colback=black!4, colframe=black!75, colbacktitle=black!75, coltitle=white, fonttitle=\bfseries\small,
  boxrule=1pt, arc=2pt, left=6pt, right=6pt, top=4pt, bottom=4pt, before skip=10pt, after skip=12pt,
  listing options={basicstyle=\ttfamily\scriptsize, upquote=true, breaklines=true, breakatwhitespace=true,
                   columns=fullflexible, breakindent=10pt}}

\promptlisting{Agent system prompt}{lst:system}{supp/prompts/2_agent_system_prompt_paper_terms.txt}
\promptlisting{Agent function definitions (name, description, parameters; * = required)}{lst:tools}{supp/prompts/3_agent_tools_paper_terms.txt}
\promptlisting{Instructions of the asset annotation prompt}{lst:annotation}{supp/prompts/1_annotation_prompt_instructions_paper.txt}
\promptlisting{Prompt of the difficulty judge for \bench-Hard (\{EXAMPLES\} and \{INITIAL\_HISTORY\} are filled per task)}{lst:judge}{supp/prompts/4_difficulty_judge_prompt.txt}

\end{document}